\documentclass{article}
\usepackage[table]{xcolor}
\definecolor{oursbg}{HTML}{F2F5F9}
\usepackage{microtype,graphicx,booktabs,amsmath,amssymb,mathtools,amsthm}
\let\originaleqref\eqref
\usepackage{amsmath,amsfonts,bm}

\def\eqref#1{equation~\ref{#1}}
\def\1{\bm{1}}

\def\rvx{{\mathbf{x}}}

\def\vzero{{\bm{0}}}
\def\vone{{\bm{1}}}
\def\vmu{{\bm{\mu}}}

\def\vd{{\bm{d}}}
\def\ve{{\bm{e}}}
\def\vf{{\bm{f}}}

\def\vh{{\bm{h}}}

\def\vv{{\bm{v}}}
\def\vw{{\bm{w}}}
\def\vx{{\bm{x}}}

\def\vz{{\bm{z}}}

\def\mA{{\bm{A}}}

\def\mC{{\bm{C}}}

\def\mF{{\bm{F}}}

\def\mI{{\bm{I}}}

\def\mK{{\bm{K}}}

\def\mP{{\bm{P}}}

\def\mS{{\bm{S}}}

\def\mSigma{{\bm{\Sigma}}}

\DeclareMathAlphabet{\mathsfit}{\encodingdefault}{\sfdefault}{m}{sl}
\SetMathAlphabet{\mathsfit}{bold}{\encodingdefault}{\sfdefault}{bx}{n}

\def\gB{{\mathcal{B}}}
\def\gC{{\mathcal{C}}}

\def\gE{{\mathcal{E}}}

\def\gI{{\mathcal{I}}}

\def\gL{{\mathcal{L}}}

\def\gP{{\mathcal{P}}}

\def\gT{{\mathcal{T}}}

\def\gX{{\mathcal{X}}}

\newcommand{\E}{\mathbb{E}}

\newcommand{\R}{\mathbb{R}}

\newcommand{\sigmoid}{\sigma}
\newcommand{\softplus}{\zeta}

\newcommand{\Var}{\mathrm{Var}}

\let\eqref\originaleqref
\usepackage{array,tabularx,caption,needspace}
\DeclareCaptionType[within=section]{notation}[Table][Notation]
\usepackage[hyperfootnotes=false]{hyperref}
\usepackage[preprint]{icml2027}
\ificmlshowauthors\else
  \PackageError{TeMP-DRE}{Author display is disabled}{Use the bundled ICML style in preprint mode.}
\fi
\hypersetup{pdfsubject={Preprint}}
\usepackage{xurl}
\usepackage[capitalize,noabbrev]{cleveref}
\newtheorem{theorem}{Theorem}
\newtheorem{proposition}{Proposition}
\newcommand{\oursrow}{\rowcolor{oursbg}\ours{} (ours)}

\providecommand{\RETURN}{\STATE \textbf{return}}
\newcommand{\ours}{\texttt{TeMP-DRE}}
\newcommand{\wt}{\boldsymbol{\omega}}
\newcommand{\proofin}[1]{\par\nopagebreak[4]\noindent
  \hyperref[#1]{\emph{Proof in Appendix~\labelcref*{#1}.}}\enspace\ignorespaces}
\newcommand{\dmu}{\,\mathrm{d}\mu}
\icmltitlerunning{Tensor Compression and Mixture-of-Paths Sampling for Density Ratio Estimation under Weak Overlap}
\begin{document}
\twocolumn[
\icmltitle{Tensor Compression and Mixture-of-Paths Sampling\texorpdfstring{\\}{ }for Density Ratio Estimation under Weak Overlap}
\begin{icmlauthorlist}
\icmlauthor{Wei Chen}{scut}\quad
\icmlauthor{Eshant English}{utokyo}\quad
\icmlauthor{Yubing Wu}{scut}\quad
\icmlauthor{Junmei Yang}{scut}\quad
\icmlauthor{Delu Zeng}{scut}
\end{icmlauthorlist}
\icmlaffiliation{scut}{South China University of Technology, Guangzhou, China.}
\icmlaffiliation{utokyo}{The University of Tokyo, Tokyo, Japan}
\icmlcorrespondingauthor{Delu~Zeng}{\href{mailto:dlzeng@scut.edu.cn}{dlzeng@scut.edu.cn}}
\icmlkeywords{Density ratio estimation, tensor trains, probability paths, weak overlap}
\vskip 0.3in
]
\printAffiliationsAndNotice{}
\begin{abstract}
Under weak overlap, a classifier can separate two populations accurately while missing orders of magnitude in their density ratio. At a fixed query, the log density can change at different rates along paths between the populations, yet the total change is the same. \ours{} compresses each observation with a tensor train that preserves channel means, mixes paths at each intermediate time and learns the increments between adjacent mixtures. One affine head predicts their sum. We derive a sharp worst-case guarantee for the endpoint curvature retained by uniform path sampling and equal interval weights. At two strengths of CIFAR-10 confidence selection, \ours{} reduces target log-ratio mean squared error by 34.5\% and 41.8\% relative to shared telescoping estimation. On held-out UCI EEG recordings, compressing the spectra reduces balanced log loss by 24\% for the same estimator.
\end{abstract}

\section{Introduction}
\label{sec:introduction}
With equal domain priors, target probabilities of 99.01\% and 99.99\% correspond to density ratios of about 100 and 10,000 \citep{menon2016}. Both predictions imply the same confident classification, yet the second observation carries a hundred times as much weight when estimating target risk \citep{sugiyama2007iwcv,sugiyama2012book} or calibrating a prediction set under covariate shift \citep{cp}. When the two populations barely overlap and we have only samples from each, how can we recover the magnitude of the ratio at a new observation?

Telescoping density-ratio estimation (TRE) replaces the direct comparison of the two populations with a sequence of local comparisons \citep{rhodes2020}. In continuous time, integrating the rate of change of the log density gives the same endpoint quantity \citep{choi2022,yu2025}. The endpoint identity leaves open which features of the observations to preserve and which intermediate populations to compare. Consider images selected by a classifier that averages each feature channel. A small change in one channel mean can move an image across a threshold and change its weight. With these features fixed, two paths may place most of the change at opposite ends of the same time grid.

\begin{figure*}[t]
\centering
\includegraphics[width=\linewidth]{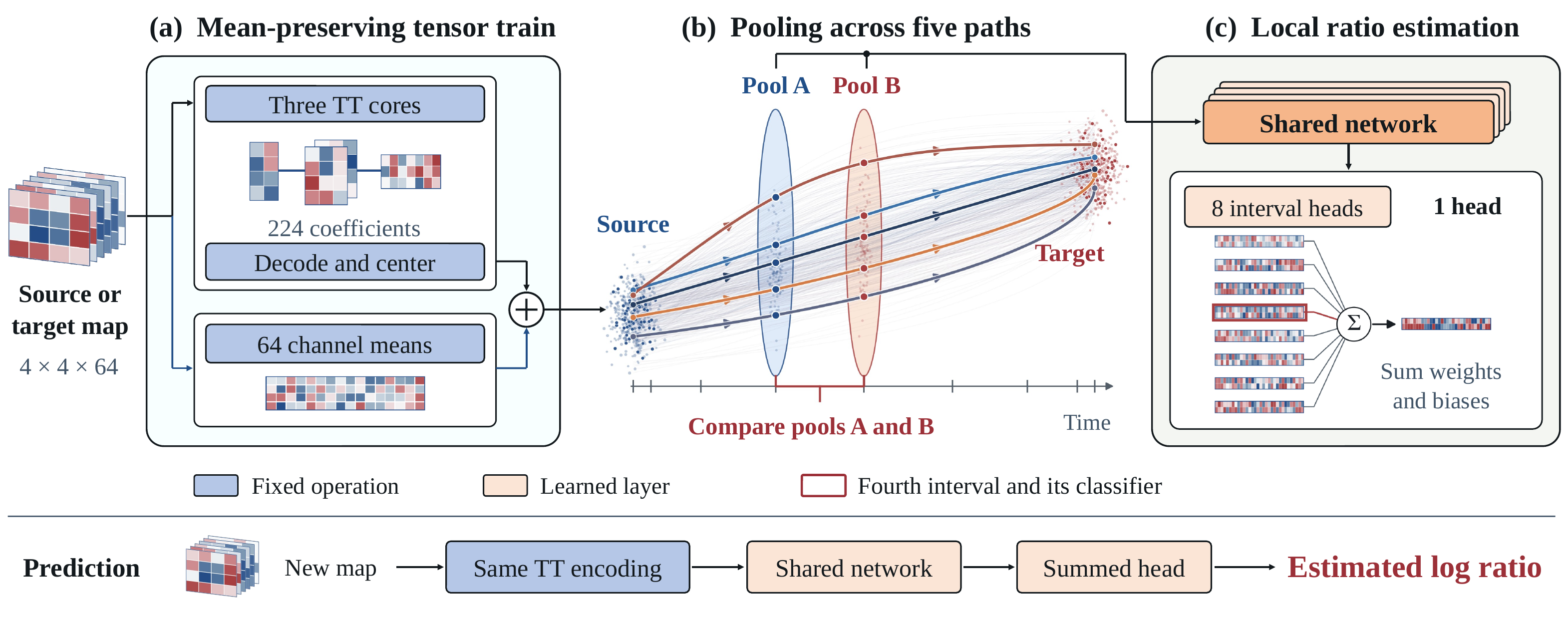}
\caption{\textbf{\ours{} estimates a log density ratio from two sample banks.}
(a) The mean-preserving tensor train (MP-TT) centers the map decoded from three cores and restores its channel means. (b) Mixture-of-Paths sampling (MoP) assigns each pair one of five schedules \citep{chen2026minpv}. Bold curves trace example pairs in one coordinate. Each slice pools paths at one time. Shared TRE \citep{rhodes2020} uses one path. (c) The highlighted Qchorda head compares pools A and B without path labels. One affine head sums all increments at prediction time (\cref{app:example}).}
\label{fig:estimator}
\end{figure*}

\ours{} combines tensor compression and a mixture of paths for density ratio estimation (\cref{fig:estimator}). We compress image maps or EEG spectra with a tensor train (TT) and retain the mean of each channel. This preserves the statistic governing image selection. Each source--target pair follows one of several paths, and we pool the resulting samples at every intermediate time. Comparing neighboring pools redistributes the local log ratios while preserving their sum, the slope of the chord joining the endpoints of the cumulative curve. By separating the slope from all changes that cancel in the sum, we can quantify how strongly the local losses constrain the ratio predicted in one pass.

On CIFAR-10 features \citep{cifar}, \ours{} lowers target log-ratio mean squared error by 34.5\% and 41.8\% relative to TRE with shared features (Shared TRE). Holding UCI EEG spectra fixed, compression lowers domain log loss on all five recording splits. With 5\% prediction smoothing for all estimators, \ours{} attains the lowest mean error on two of three controlled EEG tasks (\cref{tab:selectioneeg}).

\noindent The analysis yields three contributions.
\begin{itemize}
\setlength{\itemsep}{2pt}
\item We derive the smallest correction that restores channel means after TT compression and prove ratio preservation for selection by those means (\cref{prop:tt}).
\item We identify two gains in curvature from pooling and prove a sharp bound for uniform allocation across paths and intervals (\cref{prop:gain,prop:sharp}).
\item We separate the endpoint from zero-sum changes in the local logits and relate the training loss to time scores and original-space error (\cref{prop:continuum-unification,thm:flagship-calibration}).
\end{itemize}

\section{Problem Setup and Related Work}
\label{sec:setup}
\subsection{Problem Setup and Path Decomposition}
Given independent samples from equivalent laws $Q$ (source) and $P$ (target), we estimate $\ell_X(X)=\log(dP/dQ)(X)$ at a new observation. Neither density nor score is available. Assume $\ell_X\in L^2(P)$. For any representation $Z=\gT(X)$ we measure target log-ratio mean squared error (P-logMSE) as $\E_P[(\widehat\ell(Z)-\ell_X(X))^2]$ on the original observations.

Write $\vx$ for a vectorized value of $Z$ and $q,p$ for the corresponding densities. On $0=t_0<\cdots<t_J=1$, take densities $r_0=q,\ldots,r_J=p$ positive and finite almost everywhere under a common measure $\mu$. At fixed $\vx$, the interior terms cancel in $\ell=\log(p/q)=\sum_j\log(r_j/r_{j-1})$ \citep{rhodes2020}. For absolutely continuous log densities this sum equals $\int_0^1\partial_t\log r_t\,dt$ \citep{choi2022}.

\subsection{Related Work}
\label{sec:related}
\paragraph{Direct estimation and sufficient features.}
KLIEP minimizes a Kullback--Leibler divergence \citep{sugiyama2007kliep} and uLSIF fits the ratio by least squares \citep{kanamori2009}. Bregman divergence unifies both criteria \citep{sugiyama2012bregman} and admits a nonnegative correction for neural estimators \citep{kato2021nonnegative}. Alternatives include convex risk minimization via $f$-divergences \citep{nguyen2010convex}, Hellinger risk \citep{liu2026hellinger} and spectral estimation from moments of fixed features \citep{bach2026}. One can also model sparse changes in Markov networks \citep{liu2014sparse} or fit the ratio along learned projections \citep{wang2025projection}. We ask which ratios survive compression. A shared invertible map preserves every ratio \citep{choi2021features}. Tensor trains \citep{oseledets2011} can parameterize a density \citep{novikov2021tt}. We compress each observation and correct its channel means to retain the statistic that governs selection.

\paragraph{Classification under weak overlap.}
With equal class priors, posterior odds give the density ratio \citep{prentice1979,menon2016}. Poorly matched noise can flatten the noise-contrastive objective \citep{gutmann2010,liu2022nce}. One can reweight the noise term \citep{yu2026noisier} or warp the two domains separately \citep{fan2026warped}. Relative ratio estimation places a mixture in the denominator to bound the ratio \citep{yamada2013rulsif}. With multiple populations, class probabilities determine pairwise ratios \citep{yu2021multi}. Multinomial estimators assign each auxiliary population a class \citep{srivastava2023}. TRE fits neighboring ratios along a path \citep{rhodes2020}. Generalized geodesics \citep{kimura2025}, diffusion bridges with dequantization and endpoint coupling \citep{chen2025d3re} and time-score variance minimization \citep{chen2026minpv} guide the choice of intermediate laws. Aggregation combines fitted ratio estimators \citep{gruber2026aggregation}. \ours{} mixes samples before fitting. Each mixture enters two adjacent comparisons with opposite signs in log space, leaving the endpoint ratio unchanged.

\paragraph{Probability paths for testing and estimation.}
Two-sample tests use Pearson divergence \citep{sugiyama2011test}, held-out classification accuracy \citep{lopezpaz2017c2st} or, for symmetric interpolants, Jensen--Shannon divergence between marginals at $t$ and $1-t$ \citep{english2026generative}. We compare adjacent marginals at each query. DRE-$\infty$ extends score matching \citep{hyvarinen2005} to time and integrates the time score \citep{choi2022}. Related objectives track parameter changes \citep{williams2025} or learn spatial and noise derivatives jointly \citep{guth2025}. Conditional targets \citep{yu2025} draw on denoising and flow matching \citep{vincent2011,lipman2023fm}. Infinitesimal symmetric time shifts link classification to time-score matching \citep{yu2026stnce}. ISA-DRE aligns secants with tangents \citep{chen2025isa}, and OS-DRE integrates a temporal basis analytically \citep{chen2026osdre}. Shared TRE and \ours{} sum affine heads in one pass. We study how pooling affects the curvature of the loss for that sum.

\section{Density Ratio Estimation with \ours{}}
\label{sec:method}
Compression can erase a distinction between populations. Even when it survives, a classifier can misjudge its magnitude. We study these errors through sufficiency and the curvature of the training loss.

\subsection{Preserving evidence in a tensor train}
\label{sec:representation}
View $X\in\R^{H\times W\times C}$ as a matrix whose $n=HW$ rows index sites and whose $C$ columns index channels. With $\vone_n$ the vector of ones, the channel means are $\vmu(X)=X^\top\vone_n/n$. Preserving these means preserves confidence selection whenever the classifier depends on them alone.

We retain a compressed tensor and its original channel means. The tensor-train singular value decomposition (TT-SVD) \citep{oseledets2011} successively truncates two matrix unfoldings to ranks $k_1,k_2$. The three cores $A,B,R$ give $T(X)_{ijk}=\sum_{u=1}^{k_1}\sum_{v=1}^{k_2}A_{iu}B_{ujv}R_{vk}$ at site $(i,j)$ and channel $k$. We restore the original means by a constant shift in each channel, giving the corrected representation
\begin{equation}
 \gT(X)=T(X)+\vone_n
    [\vmu(X)-\vmu(T(X))]^\top .
 \label{eq:protected}
\end{equation}
The correction preserves centered variation. Storing the cores and means costs $Hk_1+k_1Wk_2+k_2C+C$ scalars. At ranks $(2,3)$ our $4\times4\times64$ maps require 288 scalars, but the network receives all 1,024 decoded values (\cref{app:representations}).

\Needspace{9\baselineskip}
\begin{proposition}
\label[proposition]{prop:tt}
Among arrays with mean $\vmu(X)$, the reconstruction in \cref{eq:protected} is uniquely closest to $T(X)$ in Frobenius norm. Its squared error satisfies
\begin{align}
 \|X-\gT(X)\|_F^2
 &=\|X-T(X)\|_F^2 \nonumber\\
 &\quad-n\|\vmu(X)-\vmu(T(X))\|_2^2.
 \label{eq:projection}
\end{align}
If $dP/dQ$ is a measurable function of $\vmu(X)$, the transformed laws have the same ratio at $\gT(X)$ as the original laws at $X$, almost surely.
\end{proposition}
\proofin{app:tt}
The correction is orthogonal to every centered change. The ratio after compression is $\E_Q[dP/dQ\mid Z]$, which equals $dP/dQ$ whenever the preserved means determine the ratio.

The minimum P-logMSE over predictors based on $Z$ is $\E_P[\Var_P(\ell_X(X)\mid Z)]$ (\cref{app:tt}). It vanishes under our confidence shifts because the channel means determine the margin stratum and hence the ratio.

\subsection{Pooling paths before classification}
\label{sec:pooling}
Each of $M$ paths interpolates independent source and target reconstructions. Let $p_{mj}$ be the density on path $m$ at $t_j$. Path probabilities $\pi_{jm}$ define the mixture $r_j=\sum_{m=1}^M\pi_{jm}p_{mj}$ with common endpoints $r_0=q$ and $r_J=p$.

Each classifier predicts which of two adjacent pools supplied the sample, without observing its path. The optimal logit $G_j^\star=\log(r_j/r_{j-1})$ compares mixtures. At the third interior node in \cref{fig:chords}, the pooled log ratio relative to the source is 3.11 nats, while the five individual log ratios average 2.63.

\subsection{From local logits to one prediction}
\paragraph{Quotient chord approximation (Qchorda).}
At a fixed query, logits $G_j$ give the same prediction $a=\sum_jG_j$ up to a zero-sum change. In this quotient, $a$ is the slope of the chord joining the cumulative endpoints. Set $\Phi_j=\sum_{i\le j}G_i-t_j a$ and $h_j=t_j-t_{j-1}$. Differencing gives
\begin{equation}
 G_j=h_j a+\Phi_j-\Phi_{j-1},\qquad \Phi_0=\Phi_J=0 .
 \label{eq:chord}
\end{equation}
Changing $\Phi$ redistributes the increments without changing $a$. At the population optimum, $a=\ell(\vx)$ for any pools.

\paragraph{Finite comparisons.}
Let $\softplus(z)=\log(1+\exp z)$ and write $\wt=(\omega_1,\ldots,\omega_J)$ for positive interval weights summing to one. Drawing $\rvx_j\sim r_j$ at each node, we fit the interval logits by minimizing the balanced logistic risk
\begin{equation}
 \gL(G)=\sum_{j=1}^J\omega_j\E
 [\softplus(G_j(\rvx_{j-1}))+\softplus(-G_j(\rvx_j))].
 \label{eq:loss}
\end{equation}
Pointwise strict convexity gives the unique finite-risk minimizer $G^\star$ almost everywhere. Only the node marginals enter the risk (\cref{app:id}), so common shares $\pi_{jm}=\pi_m$ let each pair follow one path throughout.

\paragraph{Folding the heads.}
The heads share a network $\vh_\psi$ and take the form $G_j(\vx)=\vw_j^\top\vh_\psi(\vx)+c_j$. After training we sum their coefficients once to obtain
\begin{equation}
 \widehat\ell(\vx)=
 \left(\sum_j\vw_j\right)^\top\vh_\psi(\vx)+\sum_j c_j.
 \label{eq:fold}
\end{equation}
Prediction takes one feature pass. Sharing interior samples between adjacent heads costs $(J+1)B$ backbone inputs per batch of $B$ pairs, independent of the path count.

\paragraph{A cancellation at initialization.}
Adjacent heads give shared samples opposite labels. At zero logits, an ordinary gradient step cancels every interior feature mean in the summed coefficients exactly when the weights are equal. Away from zero, the two fitted probabilities can differ and the interior samples contribute again (\hyperref[app:update]{Appendix~\labelcref*{app:id}}).

\subsection{Curvature of the endpoint loss}
\label{sec:info}
How strongly does the loss constrain $a$ when $\Phi$ can adjust? Fix a measurable $\vf\colon\gX\to\R^d$ with finite second moments under each candidate law. Assume the coordinates span the constant function and are linearly independent modulo $\mu$-null sets. At the true logits the interval curvature is
\begin{equation}
 \mF_j(r)=\int\frac{r_{j-1}r_j}{r_{j-1}+r_j}
                \vf\vf^\top\dmu .
 \label{eq:fisher}
\end{equation}
Each $\mF_j$ is positive definite. For a unit intercept, its diagonal entry is half the harmonic overlap used in bridge sampling \citep{hahn2009overlap}. Other directions depend on the features of the overlapping samples.

Interval perturbations $\vd_j^\top\vf$ induce an endpoint change $\vv^\top\vf$ if $\sum_j\vd_j=\vv$. Define the endpoint curvature by
\begin{equation}
 \vv^\top\mS(r,\wt)\vv
 =\min_{\sum_j\vd_j=\vv}\sum_j\omega_j
                \vd_j^\top\mF_j(r)\vd_j .
 \label{eq:profile}
\end{equation}
For fixed features realizing the true logits, this minimum second derivative gives the profiled Hessian along $\vv$.

\Needspace{10\baselineskip}
\begin{proposition}
\label[proposition]{prop:profile}
The affine heads have the following endpoint curvature and unique minimizing perturbations.
\begin{equation}
\begin{aligned}
 \mS(r,\wt)&=\left(\sum_j\omega_j^{-1}\mF_j(r)^{-1}\right)^{-1},\\
 \vd_j^\star&=\omega_j^{-1}\mF_j(r)^{-1}\mS(r,\wt)\vv .
\end{aligned}\label{eq:matrix}
\end{equation}
\end{proposition}
\proofin{app:profile}
Every feasible deviation from $\vd_j^\star$ sums to zero. Completing the square cancels the cross term and leaves a positive cost for each nonzero deviation. The inverse matrices in \cref{eq:matrix} explain why an interval with little overlap can absorb most of the endpoint change at little cost (\cref{app:two-state}).

\paragraph{Two gains from pooling.}
With common shares $\pi_m$ and fixed $\wt$, write $r^m,\bar r$ for path $m$ and the pool, $\mS_m,\bar{\mS}$ for their curvatures and $\vd_{mj},\bar\vd_j$ for the minimizers in \cref{eq:matrix} at $\vv$. Let $s_{mj}=p_{m,j-1}+p_{mj}$. Under equal priors the later node has posterior $\eta_{mj}=p_{mj}/s_{mj}$ on path $m$ and $\bar\eta_j=\bar r_j/(\bar r_{j-1}+\bar r_j)$ in the pool. Write $\|\vd\|_{\mF}^2=\vd^\top\mF\vd$.

\Needspace{10\baselineskip}
\begin{proposition}
\label[proposition]{prop:gain}
The excess curvature in direction $\vv$ satisfies
\begin{equation}
 \vv^\top\!\left(\bar{\mS}-\sum_m\pi_m\mS_m\right)\vv
 = A(\vv)+B(\vv),\label{eq:gain}
\end{equation}
where the two contributions are
\begin{align*}
 A(\vv)&=\sum_{j,m}\omega_j\pi_m
       \int s_{mj}(\eta_{mj}-\bar\eta_j)^2
       (\vf^\top\bar\vd_j)^2\dmu,\nonumber\\
 B(\vv)&=\sum_{j,m}\omega_j\pi_m
       \|\bar\vd_j-\vd_{mj}\|_{\mF_j(r^m)}^2.
\end{align*}
Thus $\bar{\mS}\succeq\sum_m\pi_m\mS_m$ in positive semidefinite order.
\end{proposition}
\proofin{app:gain}
The weighted variance $A$ measures disagreement about node labels. Completing the square on each path gives $B$, the cost of a common allocation of the endpoint change. Either term can make the gain strict.

\subsection{Choosing path shares and loss weights}
\label{sec:robust}
A design $D=(\boldsymbol{\pi},\wt)$ fixes node-specific path shares and positive normalized weights before observing curvatures. An oracle $D'$ may choose both from the same options. Write $\mS_D$ for \cref{eq:matrix}. The worst-case fraction retained is
\[
 \gC(D)=
 \inf_{\gP,\vf}\ \inf_{D'}\ \inf_{\vv\ne0}
 \frac{\vv^\top\mS_D\vv}{\vv^\top\mS_{D'}\vv}.
 \]
The infimum covers positive finite-grid libraries $\gP$ with common endpoints and features satisfying the stated conditions. Both designs use the same grid, features and heads.

\Needspace{10\baselineskip}
\begin{proposition}
\label[proposition]{prop:sharp}
For $J\geq2$, set $b_0=b_J=1$ and $b_j=\min_m\pi_{jm}$ at the interior nodes. Then
\begin{equation}
 \boxed{\gC(D)=\min_{1\leq j\leq J}
            \omega_j\min(b_{j-1},b_j).}
 \label{eq:joint}
\end{equation}
With $M$ choices per interior node the unique maximizing design assigns $1/M$ to each candidate and $1/J$ to each interval. Its guarantee is $1/(MJ)$.
\end{proposition}
\proofin{app:sharp}
The smallest path share bounds each node density from below relative to any competing pool. Monotonicity transfers this bound to curvature. A library with one decisive interval approaches equality.

\paragraph{Uniform allocation.}
With interval weights fixed, uniform sampling retains at least $1/M$ of the oracle curvature. Five paths thus give $1/5$ even across $5^7$ sequences. Allowing the oracle to reweight eight intervals gives $1/40$ for equal weights and $0.0111$ for inverse durations (minimum weight $0.0557$). \Cref{app:sharp} covers unequal candidate counts.

\subsection{The continuous limit of equal weights}
Equal weights measure changes on the index scale $u_j=j/J$. Write $t_j=\tau(u_j)$ for a smooth clock with $\tau(0)=0$, $\tau(1)=1$ and $\tau'>0$ in the interior. We relate the increments along a fixed smooth path $\rho_u=r_{\tau(u)}$ to its time score \citep{choi2022}.

\Needspace{10\baselineskip}
\begin{theorem}
\label[theorem]{prop:continuum-unification}
Let $\log\rho_u$ and a candidate time score $g(u,\vx)$ be jointly measurable and respectively $C^3$ and $C^2$ in $u$ almost everywhere. Assume uniform bounds on the first three log-density derivatives, $g$ and its first two derivatives. For $G_j=J^{-1}g((j-1/2)/J,\cdot)$ and $\omega_j=1/J$, the excess risk in \cref{eq:loss} satisfies
\begin{align}
 &J^2\big[\gL(G)-\gL(G^\star)\big] \nonumber\\
 &\quad=\frac14\int_0^1\E_{\rho_u}
 \left[(g-\partial_u\log\rho_u)^2\right]\,du
 +O(J^{-2}).\label{eq:clock}
\end{align}
\end{theorem}
\proofin{app:clock}
A symmetric expansion about each midpoint gives the squared time-score error as the leading term of the excess risk. Midpoint quadrature yields the $O(J^{-2})$ remainder after rescaling.

For $g=\tau'(u)s(\tau(u),\vx)$, the time-score error in physical time receives weight $\tau'(\tau^{-1}(t))$. On the Chebyshev grid this is $\pi\sqrt{t(1-t)}$, largest in the middle of the path.

\subsection{Error at the original observation}
\label{sec:joint-risk}
Let $Q_Z,P_Z$ be the laws of $Z=\gT(X)$ and $\ell_Z$ their log ratio. Take these laws as the path endpoints under the support assumptions in \cref{sec:setup}. Write $\Delta_{\gT}=\|\ell_X(X)-\ell_Z(Z)\|_{L^2(P)}<\infty$ for the effect of compression. For $\mC=\E_{P_Z}[\vf\vf^\top]$, the largest target squared error per unit of curvature is $\kappa(D)=\sup_{\vv\ne0}(\vv^\top\mC\vv)/(\vv^\top\mS_D\vv)$.

\Needspace{10\baselineskip}
\begin{theorem}
\label[theorem]{thm:flagship-calibration}
Suppose $G_j-G_j^\star=\vd_j^\top\vf$ with $|G_j-G_j^\star|\leq B_0$ almost everywhere for every interval. Let $\gE_D$ be the excess of \cref{eq:loss} above its minimum, and let $\widehat\ell=\sum_j G_j$. For any comparator allocation $D'$ on the same represented library and $\gC(D)>0$,
\begin{align}
 &\|\widehat\ell(\gT(X))-\ell_X(X)\|_{L^2(P)}
 \nonumber\\
 &\quad\leq \Delta_{\gT}
   +\sqrt{\frac{\kappa(D')\,\gE_D}
             {\nu(B_0)\,\gC(D)}} ,
 \label{eq:joint-risk}
\end{align}
where $\nu(b)=\int_0^1(1-s)e^{-sb}\,ds$.
\end{theorem}
\proofin{app:joint-risk}
Bounded errors limit the decay of logistic curvature. Profiling gives $\kappa(D)$, and \cref{prop:sharp} compares allocations. The triangle inequality adds $\Delta_{\gT}$, zero for MP-TT when channel means determine the ratio. \Cref{fig:switch} illustrates the gain (\cref{app:switch}).

\subsection{Training and inference}
\label{sec:implementation}
\Cref{alg:main} uses $M=5$ schedules $\gI_{1:M}$ \citep{chen2026minpv} from \cref{app:design} and $J=8$ intervals with $\tau(u)=(1-\cos(\pi u))/2$. We assign one schedule to each pair of encoded samples, balancing counts randomly and rotating remainders across updates. The entries of $\epsilon_Q,\epsilon_P$ are independent standard normals. We update the network and head parameters $\theta$ using the batch average $\widehat{\gL}$ of \cref{eq:loss}.

\begin{algorithm}[H]
\caption{\ours{} for tensor observations}
\label{alg:main}
\begin{algorithmic}[1]
\REQUIRE Samples $S_Q,S_P$, schedules $\gI_{1:M}$, batch size $B$
\STATE $\gB_Q,\gB_P\gets\gT(S_Q),\gT(S_P)$ via \cref{eq:protected}
\FOR{each update}
\STATE $U,V\gets B$ independent pairs from $\gB_Q,\gB_P$
\STATE $X_0,X_J\gets U+10^{-3}\epsilon_Q,V+10^{-3}\epsilon_P$
\STATE $m\gets\mathrm{BalancedAssignment}(B,M)$
\STATE $X_j\gets\gI_m(X_0,X_J,t_j)$ for $0<j<J$
\STATE $H_{0:J}\gets\vh_\psi(X_{0:J})$
\STATE $G_j(X_i)\gets\vw_j^\top H_i+c_j$ for $i=j-1,j$
\STATE $\theta\gets\mathrm{Adam}(\theta,\mathrm{clip}_{\lambda}(\nabla_\theta\widehat{\gL}))$
\ENDFOR
\STATE $\vw,c\gets\sum_j\vw_j,\sum_j c_j$
\RETURN $X\mapsto\vw^\top\vh_\psi(\gT(X))+c$
\end{algorithmic}
\end{algorithm}
Before each Adam update \citep{kingma2015adam}, we clip the global gradient norm at $\lambda\approx0.053315$ (\cref{app:fit}). Gaussian noise gives the training laws common support. The bound in \cref{eq:joint-risk} uses the same endpoints for fitting and evaluation. We test on clean inputs, so the error includes any bias from training noise.

\section{Experiments}
\label{sec:experiments}
\paragraph{Confidence-based selection.}
We stratify $4\times4\times64$ maps from a frozen CIFAR-10 classifier \citep{cifar} by the gap between the top two logits. Only the masses of the four strata change. We chose this setting after observing different rankings across shifts.

In the lowest-margin stratum, the source and target masses are $0.3\%$ and $90\%$ for Selection I and $0.01\%$ and $96\%$ for II. The maximum ratios are 300 and 9,600. Harmonic overlap $\int 2pq/(p+q)\dmu$ falls from 0.04462 to 0.00392 as selection strengthens (\cref{app:selection}).

\begin{table}[t]
\centering
\caption{\textbf{Confidence selection.} P-logMSE ($\downarrow$), mean $\pm$ sample SD over five paired splits. NFE counts network evaluations per query. Bold and underline mark the top two means.}
\label{tab:joint}
\footnotesize
\setlength{\tabcolsep}{2.5pt}
\setlength{\extrarowheight}{0.5pt}
\begin{tabularx}{\linewidth}{>{\raggedright\arraybackslash}Xcrr}
\toprule
Estimator & NFE & Selection I & Selection II\\
\midrule
KLIEP & n/a & $17.99\pm1.16$ & $133.04\pm2.55$ \\
uLSIF & n/a & $80.96\pm93.69$ & $194.32\pm135.44$ \\
\midrule
NCE & 1 & $8.74\pm2.82$ & $\underline{18.77}\pm7.54$ \\
Shared TRE & 1 & $\underline{7.71}\pm0.62$ & $18.89\pm4.33$ \\
\midrule
DRE-$\infty$ & 50 & $11.84\pm0.67$ & $42.14\pm9.38$ \\
D$^3$RE & 50 & $17.46\pm2.66$ & $38.81\pm11.11$ \\
ISA-DRE & 50 & $32.52\pm5.94$ & $82.18\pm3.10$ \\
OS-DRE & 1 & $19.63\pm2.56$ & $55.97\pm6.49$ \\
\midrule
\oursrow & 1 & $\mathbf{5.05}\pm0.73$ & $\mathbf{11.00}\pm2.48$
\\
\bottomrule
\end{tabularx}
\end{table}

\begin{figure*}[t]
\centering
\includegraphics[width=\linewidth]{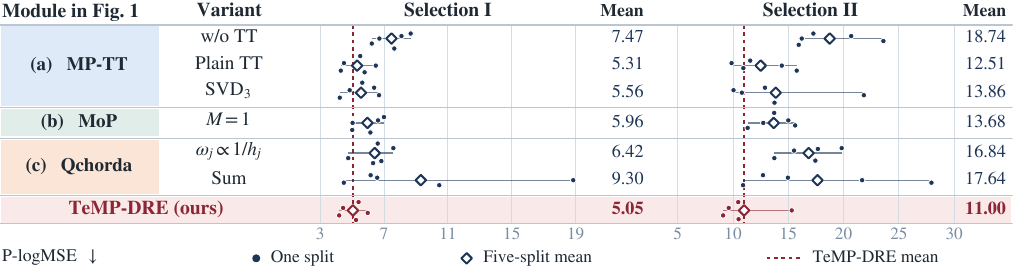}
\caption{\textbf{Ablations under confidence selection.} Plain TT drops mean correction, SVD$_3$ retains it, and $M=1$ uses the trigonometric path. Inverse weights favor short intervals. Sum uses endpoints only. Dots show five paired splits and diamonds show their means.}
\label{fig:components}
\end{figure*}

\paragraph{Matched evaluation.}
We match samples and queries across methods. Neural models share the width-64 backbone initialization and use 128 samples per domain for 600 Adam updates \citep{kingma2015adam}. We check balanced validation log loss every 50 steps, add early checks for EEG selection (\cref{app:selectioneeg}) and select the earliest minimum.

\paragraph{Tensor inputs.}
MP-TT uses ranks $(2,3)$ on images, UCI ($4\times5\times14$) and Helsinki ($15\times5\times8$), and $(2,1)$ on Sleep-EDF ($14\times5\times2$). Both EEG selection tasks preserve means per lead over time and frequency. The \mbox{w/o TT} control keeps the five paths \citep{chen2026minpv} and equal weights.

\paragraph{Baselines.}
KLIEP \citep{sugiyama2007kliep} and uLSIF \citep{kanamori2009} fit kernel ratios. NCE \citep{gutmann2010,menon2016} compares endpoints and Shared TRE \citep{rhodes2020} compares neighbors on a trigonometric path. DRE-$\infty$ \citep{choi2022} and D$^3$RE \citep{chen2025d3re} integrate time scores, ISA-DRE \citep{chen2025isa} integrates secants and OS-DRE \citep{chen2026osdre} integrates a temporal basis analytically. All eight use uncompressed inputs (\cref{app:scores}).

\begin{table}[t]
\centering
\caption{\textbf{UCI EEG spectra.} Mean $\pm$ sample SD over five recording splits. Only compression differs in the last two rows. Bold and underline mark the best and second-best means.}
\label{tab:clinical}
\footnotesize\setlength{\tabcolsep}{1.5pt}
\begin{tabularx}{\linewidth}{@{}>{\raggedright\arraybackslash}Xrr@{}}
\toprule
Estimator & AUROC $\uparrow$ & Log loss $\downarrow$\\
\midrule
KLIEP & $0.7945\pm0.0499$ & $2.8524\pm0.7058$ \\
uLSIF & $0.6128\pm0.0295$ & $2.6741\pm0.6917$ \\
\midrule
NCE & $0.9854\pm0.0106$ & $0.1917\pm0.1126$ \\
Shared TRE & $\underline{0.9867}\pm0.0114$ & $\underline{0.1488}\pm0.0764$ \\
\midrule
DRE-$\infty$ & $0.9800\pm0.0108$ & $0.1935\pm0.0708$ \\
D$^3$RE & $0.9783\pm0.0159$ & $0.1889\pm0.0603$ \\
ISA-DRE & $0.6230\pm0.2093$ & $0.6919\pm0.0458$ \\
OS-DRE & $0.9627\pm0.0228$ & $0.2498\pm0.0823$ \\
\midrule
w/o TT & $0.9856\pm0.0130$ & $0.1558\pm0.0902$ \\
\midrule
\oursrow & $\mathbf{0.9918}\pm0.0076$ & $\mathbf{0.1185}\pm0.0755$
\\
\bottomrule
\end{tabularx}
\end{table}
\begin{figure}[t]
\centering
\includegraphics[width=\linewidth]{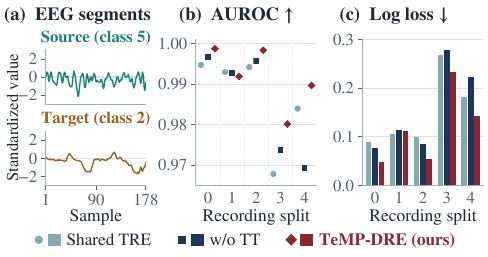}
\caption{\textbf{UCI EEG.} (a) First held-out segment per domain in split 0. (b--c) AUROC and balanced log loss by recording split. The \mbox{w/o TT} control keeps the paths and loss of \ours{} (ours).}
\label{fig:ucisegments}
\end{figure}

\subsection{RQ1. How accurate are the estimates?}
\ours{} ranks first among nine estimators (\cref{tab:joint}). It reduces P-logMSE by 34.5\% and 41.8\% relative to Shared TRE, winning nine of ten splits. Against NCE the reductions are 42.2\% and 41.4\%, with wins on all ten.

\ours{} beats each score method on all ten splits. Relative to the best in each setting, error falls by 57.3\% on Selection I (DRE-$\infty$) and 71.7\% on II (D$^3$RE). OS-DRE selects step 600 six times and \ours{} twice (\cref{tab:checkpoints}). In simulated EEG synchrony \citep{mne_eegbci,schalk2004}, NCE and Shared TRE beat both five-path fits at all three correlations (\cref{tab:synchrony}).

\paragraph{Answer to RQ1.}
\ours{} leads under confidence selection and NCE leads on simulated EEG synchrony.

\begin{table}[t]
\centering
\caption{\textbf{Supervision and ablations.} P-logMSE ($\downarrow$), mean $\pm$ sample SD over five splits. The shaded row is \ours{} (ours). Bold and underline mark the two lowest means.}
\label{tab:factorial}
\footnotesize\setlength{\tabcolsep}{3pt}
\begin{tabularx}{\linewidth}{@{}>{\centering\arraybackslash}X>{\centering\arraybackslash}X>{\centering\arraybackslash}Xrr@{}}
\toprule
MP-TT & MoP & $\omega_j{=}\tfrac1J$ & Selection I & Selection II\\
\midrule
\multicolumn{5}{@{}l}{\emph{Endpoint sum}}\\
$-$ & n/a & n/a & $8.83\pm1.68$ & $26.46\pm6.59$ \\
$\checkmark$ & n/a & n/a & $9.30\pm5.77$ & $17.64\pm7.06$
\\
\midrule
\multicolumn{5}{@{}l}{\emph{Local chord supervision}}\\
$-$ & $-$ & $-$ & $9.08\pm1.57$ & $25.18\pm5.89$ \\
\midrule
$\checkmark$ & $-$ & $-$ & $6.14\pm0.77$ & $14.10\pm1.30$ \\
$-$ & $\checkmark$ & $-$ & $11.12\pm1.61$ & $31.87\pm3.99$ \\
$-$ & $-$ & $\checkmark$ & $7.71\pm0.62$ & $18.89\pm4.33$ \\
\midrule
$\checkmark$ & $\checkmark$ & $-$ & $6.42\pm1.04$ & $16.84\pm2.31$ \\
$\checkmark$ & $-$ & $\checkmark$ & $\underline{5.96}\pm0.91$ & $\underline{13.68}\pm1.73$ \\
$-$ & $\checkmark$ & $\checkmark$ & $7.47\pm0.99$ & $18.74\pm3.31$ \\
\midrule
\rowcolor{oursbg}$\checkmark$ & $\checkmark$ & $\checkmark$ & $\mathbf{5.05}\pm0.73$ & $\mathbf{11.00}\pm2.48$
\\
\bottomrule
\end{tabularx}
\end{table}

\begin{figure}[t]
\centering
\includegraphics[width=\linewidth]{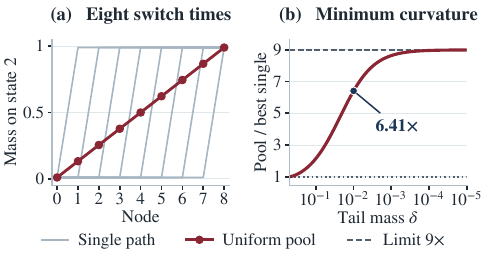}
\caption{\textbf{Two-state example.} (a) Mass on state 2 jumps from $\delta$ to $1-\delta$ once per path. (b) With equal weights, the ratio of minimum curvatures is $6.41$ at $\delta=0.01$ and tends to nine as $\delta\to0$.}
\label{fig:switch}
\end{figure}

\subsection{RQ2. What survives compression?}
Plain TT changes the stratum of 5,004 of 40,000 images. Mean correction restores every assignment (maximum mean error below $1.44\times10^{-6}$) while reducing relative squared reconstruction error from 17.31\% to 16.69\%.

Correction lowers P-logMSE on four of five splits per setting. MP-TT beats mean-corrected rank-three SVD with 288 versus 304 coefficients (\cref{tab:variants}). Against raw maps, errors fall by 32.4\% and 41.3\%, with gains on all ten splits (\cref{fig:components}). The means alone do better still at 4.04 and 6.36.

\paragraph{Answer to RQ2.}
MP-TT preserves the channel means that determine the exact ratio under confidence selection.

\subsection{RQ3. Which local comparisons help?}
In \cref{tab:factorial}, a dash denotes raw maps, one trigonometric path or inverse-duration weights. With equal local weights, Shared TRE uses one path, \mbox{w/o TT} pools five paths and \ours{} adds MP-TT.

\begin{table}[t]
\centering
\caption{\textbf{EEG selection.} Inference time per window includes MP-TT where used and 5\% smoothing for all methods. \Cref{tab:selectioncost} gives group SDs and task times.}
\label{tab:selectioneeg}
\footnotesize
\setlength{\tabcolsep}{3pt}
\setlength{\aboverulesep}{2pt}\setlength{\belowrulesep}{2pt}
\begin{tabularx}{\linewidth}{@{}>{\raggedright\arraybackslash}Xrrrr@{}}
\toprule
& \multicolumn{3}{c}{P-logMSE $\downarrow$} & Time $\downarrow$\\
\cmidrule(lr){2-4}
Estimator & Sleep peak & Sleep mean & Helsinki & ($\mu$s)\\
\midrule
Logistic & $10.3681$ & $2.8489$ & $6.7234$ & $\mathbf{3.1}$ \\
Gaussian & $13.5079$ & $6.8718$ & $10.4330$ & $68.0$ \\
\midrule
KLIEP & $8.3757$ & $5.6434$ & $8.6817$ & $20.1$ \\
uLSIF & $14.0874$ & $10.0003$ & $8.7137$ & $\underline{13.6}$ \\
\midrule
NCE & $\underline{8.1276}$ & $2.8022$ & $6.8200$ & $25.4$ \\
Shared TRE & $8.1389$ & $2.6185$ & $\underline{6.4875}$ & $20.0$ \\
\midrule
DRE-$\infty$ & $8.4727$ & $3.0212$ & $6.6550$ & $2433.1$ \\
D$^3$RE & $8.4945$ & $2.9442$ & $6.5690$ & $2421.0$ \\
ISA-DRE & $8.2319$ & $8.6304$ & $8.2038$ & $3238.5$ \\
OS-DRE & $8.1366$ & $\mathbf{2.5435}$ & $6.8187$ & $28.4$ \\
\midrule
\oursrow & $\mathbf{7.8300}$ & $\underline{2.5454}$ & $\mathbf{6.4723}$ & $62.4$
\\
\bottomrule
\end{tabularx}
\end{table}

\begin{figure*}[t]
\centering
\includegraphics[width=\linewidth]{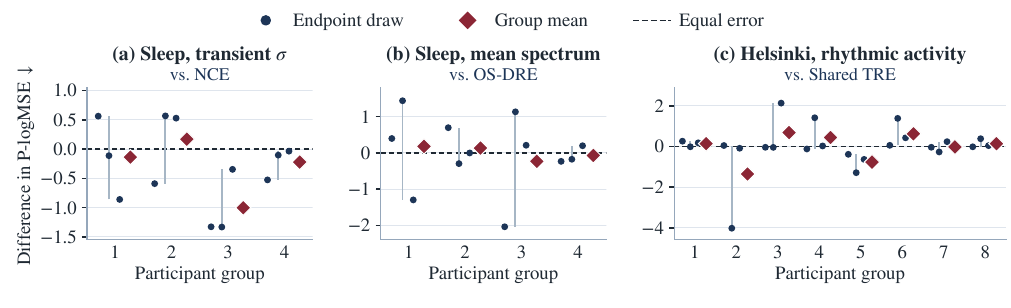}
\caption{\textbf{Paired P-logMSE differences.} Negative values favor \ours{} (ours) over the best baseline by task mean. Diamonds average three draws on fixed test blocks, with lines spanning the draws. Sleep-EDF panels share groups. Vertical scales differ across tasks.}
\label{fig:selectioneeg}
\end{figure*}

\paragraph{Pooling and weighting.}
When paths switch at different times, pooling can increase minimum curvature beyond the best single path (\cref{fig:switch}). On MP-TT maps it raises error with inverse weights but wins four of five splits per setting with equal weights. Gains shrink on raw maps (\cref{app:controls}). With MP-TT and MoP fixed, switching to equal weights reduces error by 21.3\% and 34.7\%, with gains on all ten splits. On Selection II, squared mean error falls from 9.41 to 2.04 as variance rises from 7.43 to 8.96.

\paragraph{Local supervision.}
With MP-TT, fitting local logits lowers error by 45.7\% and 37.6\% versus fitting their sum (four and five wins). Both fits share initialization and head folding but differ in clipping (\cref{app:fit}). Single-head NCE on MP-TT gives $6.36\pm0.69$ and $15.02\pm5.51$.

\paragraph{Answer to RQ3.}
With MP-TT, pooling lowers error for equal weights and raises it for inverse weights.

\subsection{RQ4. What do the estimates recover?}
\label{sec:eeg}
\paragraph{Unseen recordings.}
We split 200 UCI EEG recordings \citep{ucieeg} into disjoint sets (class 2 target, class 5 source). Each has 23 segments of 178 samples. MP-TT preserves each frequency bin's mean across 20 windows.

\ours{} leads both columns of \cref{tab:clinical}. MP-TT lowers balanced log loss relative to both \mbox{w/o TT} and plain TT on every split. Its mean loss of 0.1185 is 23.9\% below \mbox{w/o TT} (0.1558) and 19.1\% below plain TT (0.1464). Area under the ROC curve (AUROC) rises on four splits versus \mbox{w/o TT} (\cref{fig:ucisegments}). Uncompressed waveforms give a loss of 0.3626 and spectral means alone give 0.0950 (\cref{app:eegcontrols}).

\paragraph{Known ratios on recorded EEG.}
The target $P$ is uniform over recorded windows. The source $Q$ favors transient peaks or high mean spectral contrast in Sleep-EDF \citep{sleep_edf,pollard2026physionet} and sustained spectral contrast across leads in Helsinki \citep{stevenson2019neonatal}. Only the evaluator knows the sampling law, with $\int\min(p,q)\dmu\approx0.135$ in all three tasks (\cref{app:selectioneeg}).

\paragraph{Prediction smoothing.}
After validation, we smooth each $\widehat r=\exp(\widehat\ell)$ with $\eta=0.05$, giving $\widehat r_\eta=(19\widehat r+1)/(19+\widehat r)$. We weight by $\widehat r_\eta\in[1/19,19]$ and score $\log\widehat r_\eta$ against $\ell_X$. The early checks and smoothing reflect exploratory comparisons on overlapping test blocks.

\paragraph{Ratio accuracy.}
\ours{} leads NCE in three of four groups under transient selection. OS-DRE leads by 0.0019 under mean-spectrum selection (\cref{tab:selectioneeg}). In Helsinki, \ours{} beats Shared TRE by 0.0152 on average but wins only three of eight groups. Omitting group 2 reverses the ranking (\cref{fig:selectioneeg,app:selectiongroups}).

\paragraph{Inference time.}
We time single windows on one Apple M5 CPU thread and average tasks equally. \ours{} takes $62.4\,\mu$s including MP-TT, versus $20.0\,\mu$s for Shared TRE and $28.4\,\mu$s for OS-DRE. The three methods using 50 network evaluations take 2.42--3.24 ms (\cref{app:fit}).
\paragraph{Target averages.}
Shared TRE better estimates nightly relative $\sigma$ power under transient selection and the seizure time fraction in Helsinki (\cref{app:selectiondetails,tab:selectiongroups}). Under transient selection, \ours{} gives 1.0360 percentage points of error versus 1.0183 without weighting. In Helsinki, Shared TRE gives 6.25 points versus 6.47 for \ours{}, including eight seizure-free test records with zero error for every method. On mean-spectrum selection, logistic weighting achieves 0.70 points versus 1.07 for \ours{}.

\Needspace{5\baselineskip}
\paragraph{Weighted prediction sets.}
At 90\% nominal coverage, weighted split conformal prediction \citep{cp} with randomized adaptive sets \citep{romano2020} and \ours{} covers 85.9\% and 86.7\% of target images with 3.20 and 5.94 labels per set. Relative to supervising the sum, coverage gains of 2.1 and 4.2 points cost 0.02 and 0.38 labels. On Selection II, ISA-DRE reaches 87.1\% with 2.50 labels despite higher P-logMSE (\cref{tab:sets}).

\paragraph{Answer to RQ4.}
Lower ratio error need not improve weighted averages or prediction sets.

\section{Conclusion and Limitations}
\ours{} preserves the channel means that determine the ratio under confidence selection. It learns local changes between mixtures and sums them in one affine head. Uniform path sampling and equal weights maximize the worst-case curvature guarantee. At both selection strengths, local training yielded lower error than fitting the sum directly.

On recorded EEG, smoothing bounds the weights and can bias them. In Helsinki, the ranking of the two leading methods reverses when the goal changes from estimating ratios to recovering seizure time fractions.

\section*{Impact Statement}
Importance weights govern each observation's influence on a target estimate \citep{sugiyama2012book}. Larger prediction sets can improve coverage at the cost of more labels to consider. Our EEG study measures domain discrimination and recovers averages under simulated sampling. It uses expert annotations without evaluating a clinical seizure detector.

\section*{AI Disclosure Statement}
Generative AI assisted with research design, mathematical derivations, experimental implementation, numerical checks, literature search, manuscript drafting and figure code. The figures use recorded observations, saved model predictions and the distributions specified in the text.
\urlstyle{rm}
\def\UrlBreaks{\do\/\do\_\do\=\do\?\do\&\do\#\do\-\do\+}
\setlength{\bibsep}{3pt plus 1pt minus 1pt}
\bibliography{references}
\bibliographystyle{icml2027}
\clearpage
\appendix
\onecolumn
\setlength{\parskip}{3pt plus 0.8pt minus 0.6pt}
\section{Proofs and Derivations}
\label{app:proofs}
Let $\mu$ be a common $\sigma$-finite measure, such as Lebesgue measure on $\R^d$ or counting measure on a finite set. All candidate densities are measurable, integrate to one, and are positive and finite almost everywhere on a common support. Finite unions of the exceptional sets are null. We treat each allocation as fixed when differentiating the population loss.

\subsection{Projection, sufficiency and pointwise risk}
\label{app:tt}
\begin{proof}[Proof of \cref{prop:tt}]
We first split the reconstruction error into its constant and centered spatial components. Then we identify the ratio after a deterministic map and evaluate the prediction error on the original input.

\paragraph{Projection.}
Let $\mP=\vone_n\vone_n^\top/n$ denote the orthogonal projection onto spatially constant columns. Then $\gT(X)=\mP X+(\mI_n-\mP)T(X)$. Any other feasible array $Y$ satisfies $\mP Y=\mP X$. Consequently $Y-\gT(X)$ has centered columns, whereas $\gT(X)-T(X)$ has constant columns. Orthogonality in the Frobenius inner product gives
\[
 \|Y-T(X)\|_F^2=\|Y-\gT(X)\|_F^2+\|\gT(X)-T(X)\|_F^2.
\]
The first term vanishes exactly at $Y=\gT(X)$. Taking $Y=X$ gives \cref{eq:projection} since the constant correction has $n$ identical rows. The optimality here is over all corrections to the specified TT reconstruction.

\paragraph{Transformed ratio.}
Let $P_Z,Q_Z$ be the pushforwards of the endpoint laws under a measurable version of the chosen compression. For any bounded measurable function $h$,
\[
 \int h\,dP_Z=\E_Q[h(Z)\exp(\ell_X(X))]
 =\E_Q[h(Z)\E_Q[\exp(\ell_X(X))\mid Z]].
\]
Hence $dP_Z/dQ_Z$ at $Z$ is a version of the inner conditional expectation. This argument applies also when $Z$ lies on a low-dimensional subset of the ambient array space. If $\exp(\ell_X(X))=g(\vmu(X))$, mean preservation makes it equal to $g(\vmu(Z))$ and thus measurable with respect to $Z$. The conditional expectation then recovers the original ratio.

\paragraph{Endpoint risk.}
Write $\ell_Z$ for the represented log ratio and $m(Z)=\E_P[\ell_X(X)\mid Z]$. For any square-integrable predictor $a(Z)$, expanding around $m(Z)$ gives
\[
 \E_P[(a(Z)-\ell_X(X))^2]
 =\E_P[\Var_P(\ell_X(X)\mid Z)]+\E_P[(a(Z)-m(Z))^2].
\]
 The cross term integrates to zero because $m(Z)-\ell_X(X)$ has zero conditional mean under $P$. Under the ratio condition $\ell_X(X)=\ell_Z(Z)$ almost surely, which completes the risk identity.
\end{proof}

\subsection{Identification and pooling}
\label{app:id}
\begin{proof}[Identification of the interval logits]
We show that the optimum is determined separately by each pair of neighboring marginals. At a query where $a=r_{j-1}(\vx)>0$ and $b=r_j(\vx)>0$, define $l(z)=a\softplus(z)+b\softplus(-z)$. Writing $\sigmoid(z)=(1+e^{-z})^{-1}$ gives $l'(z)=(a+b)\sigmoid(z)-b$ and $l''(z)=(a+b)\sigmoid(z)\sigmoid(-z)>0$. The unique minimum is at $z=\log(b/a)$. Its risk density is bounded by $l(0)=(a+b)\log 2$, which is integrable. Each measurable logit with finite risk has a nonnegative pointwise excess. Since every $\omega_j$ is positive, equality of the total risk with the minimum forces every excess to vanish almost everywhere. The same argument applies to any jointly realizable class. Summing these minimizing logits cancels the interior log densities and leaves $\log(p/q)$.

Finally, linearity of expectation evaluates each summand using only the marginal law of its argument. Hence the coupling between different nodes in a row has no effect on the expected risk at a fixed predictor. This proves all three claims.
\end{proof}

\paragraph{The quotient representation.}
If $G$ and $G'$ have equal sums, their cumulative difference $H_j=\sum_{i\le j}(G_i-G_i')$ has $H_0=H_J=0$ and $G_j-G'_j=H_j-H_{j-1}$. Conversely, every such difference sums to zero. Thus the equivalence class of $G$ modulo the kernel of summation is indexed by its scalar sum. For logit perturbations with coefficients $\vd_j$ and sum $\vv$, the associated change of potential has coefficients $\sum_{i\le j}\vd_i-t_j\vv$. This realizes every redistribution in \cref{eq:profile}.

\paragraph{What happens to the sum during a gradient step.}
\label{app:update}
Append 1 to each feature vector to obtain $\tilde\vh$ and include the intercept in $\tilde\vw_j$. Let $\bar\vh_j$ be the empirical mean of $\tilde\vh$ at node $j$. Denote a batch average at node $j$ by $\widehat\E_j$ and write $d(z)=\sigmoid(z)-1/2$. For a simultaneous step of size $\eta$ on the empirical version of \cref{eq:loss}, the change in $\tilde\vw_\star=\sum_j\tilde\vw_j$ is
\[
 \Delta\tilde\vw_\star =
 -\frac{\eta}{2}\left[\omega_1\bar\vh_0-\omega_J\bar\vh_J+
 \sum_{j=1}^{J-1}(\omega_{j+1}-\omega_j)\bar\vh_j\right]
 -\eta\sum_{j=1}^J\omega_j(\widehat\E_{j-1}+\widehat\E_j)
 [d(G_j)\tilde\vh].
\]
Indeed, differentiating the two softplus terms gives $\sigmoid(G_j)$ and $\sigmoid(G_j)-1$. Splitting these into their constant and centered parts gives the formula after collecting neighboring terms. At zero logits the last sum vanishes. With shared node samples, cancellation of every interior coefficient for arbitrary feature means requires $\omega_{j+1}=\omega_j$ for every $j$. Normalization then gives $\omega_j=1/J$. At later steps the centered probabilities retain the influence of interior samples. This identity concerns an ordinary gradient step on the affine coefficients. Adam rescales each parameter's update separately \citep{kingma2015adam}.

\subsection{Curvature after profiling}
\label{app:profile}
\begin{proof}[Proof of \cref{prop:profile}]
We first compute the second derivative in a feature direction and then find the least costly way of moving the endpoint. Let $\vf$ be as in \cref{sec:info}. For each interval both $(a+b)\|\vf\|$ and $(a+b)\|\vf\|^2$ are integrable, by the finite second moments and Cauchy--Schwarz. Bounded logistic derivatives justify differentiation under the integral by dominated convergence. Evaluating $l''$ above at $\log(b/a)$ gives $ab/(a+b)$, hence \cref{eq:fisher}. This density is positive almost everywhere. Independence of the feature functions makes $\mF_j$ positive definite.

Put $\mA_j=\omega_j\mF_j$ and $\mK=\sum_j \mA_j^{-1}$. All these matrices are positive definite. For given $\vv$, the vectors $\vd_j=\mA_j^{-1}\mK^{-1}\vv$ sum to $\vv$. Every competing allocation can be written as $\vd_j+\ve_j$ with $\sum_j \ve_j=\vzero$. Completing the square gives
\[
 \sum_j\|\vd_j+\ve_j\|_{\mA_j}^2
  =\vv^\top \mK^{-1}\vv
   +2\left(\sum_j \ve_j\right)^\top \mK^{-1}\vv
   +\sum_j\|\ve_j\|_{\mA_j}^2 .
\]
The middle term vanishes. The final term is zero exactly at $\ve_j=\vzero$ for every $j$. Hence the minimizing allocation is unique and its quadratic form is precisely the one in \cref{eq:matrix}.
\end{proof}

\paragraph{A two-state example.}
\label{app:two-state}
Consider a single-channel map with diagonal entries $(4,2)$ and a second map with entries $(4,0)$ on the diagonal. All other entries are zero. A rank-one TT gives the second map for both observations, hence an induced density ratio of one. Adding $0.5$ to each entry of the first reconstruction restores its mean of $1.5$. The second map has mean one and needs no correction. The two represented inputs are now distinct, so the ratio at the first input is once again $0.32/0.02=16$.

The five midpoint laws assign the first input probabilities of $0.04,0.05,0.07,0.10$ and $0.14$. Uniform sampling gives a midpoint mass of $0.08$. The factors along the first path are $2$ and $8$, while the factors through the pool are $4$ and $4$. Both products give the ratio $16$. Suppose we use the two state indicators as features, put the midpoint at time $1/2$ and give each interval weight $1/2$. If $m$ is the midpoint mass, \cref{eq:fisher,eq:matrix} give the curvature for a unit change in the first state's log ratio as $[2(1/0.02+2/m+1/0.32)]^{-1}$. This equals $0.00485$ to five decimal places for the first path and $0.00640$ for the pool. Here the pooled midpoint lies on the chord. For a general library, either sign of the residual in \cref{eq:chord} is possible.

\subsection{Exact decomposition of the pooling gain}
\label{app:gain}
\begin{proof}[Proof of \cref{prop:gain}]
We compare the pooled curvature to the single-path curvatures twice, first at the same perturbation and then at each path's minimizing perturbation. Fix $j$ and let $\bar s_j=\sum_m\pi_m s_{mj}$. The pooled posterior satisfies $\bar s_j\bar\eta_j=\sum_m\pi_m s_{mj}\eta_{mj}$. Expanding the weighted variance of the individual posterior probabilities gives the pointwise identity
\begin{align*}
 \bar s_j\bar\eta_j(1-\bar\eta_j)
 -\sum_m\pi_m s_{mj}\eta_{mj}(1-\eta_{mj})
 &=\sum_m\pi_m s_{mj}\eta_{mj}^2-\bar s_j\bar\eta_j^2\\
 &=\sum_m\pi_m s_{mj}(\eta_{mj}-\bar\eta_j)^2 .
\end{align*}
The second moments are finite, so we can multiply by $(\vf^\top\bar\vd_j)^2$, integrate and sum with weights $\omega_j$ to obtain
\[
 \vv^\top\bar{\mS}\vv
 = A(\vv)+\sum_m\pi_m\sum_j\omega_j
        \|\bar\vd_j\|_{\mF_j(r^m)}^2.
\]
For each $m$, both $\bar\vd_j$ and $\vd_{mj}$ sum to $\vv$. By the completed square in \cref{app:profile}, the inner sum equals
$\vv^\top\mS_m\vv+\sum_j\omega_j\|\bar\vd_j-\vd_{mj}\|_{\mF_j(r^m)}^2$.
Substituting this expression proves \cref{eq:gain}. Each residual is a sum of nonnegative terms, so the matrix inequality follows in every direction.
\end{proof}

\subsection{A sharp worst-case allocation bound}
\label{app:sharp}
\begin{proof}[Proof of \cref{prop:sharp}]
We first establish pointwise domination, then construct a family approaching equality in a single feature direction. The construction also identifies the least protected interval of an arbitrary design.

\paragraph{Lower bound.}
Let $r_j$ and $r'_j$ denote the node densities of $D$ and any competing $D'$. For each internal node, $\pi_{jm}\ge b_j\pi'_{jm}$ for every $m$, so $r_j\ge b_j r'_j$. At the endpoints the same statement holds with equality. The function $H(a,b)=ab/(a+b)$ is increasing in each argument on the positive quadrant and positively homogeneous of degree one. Extend it by $H(0,0)=0$. Applying both properties to each pair of node densities in \cref{eq:fisher} yields $\mF_j(r)\succeq \min(b_{j-1},b_j)\,\mF_j(r')$.
Set $c=\min_j\omega_j\min(b_{j-1},b_j)$. Since $\omega'_j\le 1$, we have $\omega_j\mF_j(r)\succeq c\,\omega'_j\mF_j(r')$. Sum the quadratic forms for any common feasible allocation and minimize over that same constraint set. This proves $\mS_D\succeq c\mS_{D'}$.

\paragraph{A library with one decisive interval.}
Choose $k$ attaining the minimum in $c$ and let $i\in\{k-1,k\}$ have the smaller share $b_i$. In a tie choose an interior node, which exists since $J\ge2$. At $i$, choose a candidate $m_\star$ attaining $b_i$. Take $0<\epsilon<\min(1/2,(J-1)^{-2})$. Let the observation be $(Z,U)$, where $Z\in\{0,1\}$ and $U$ is an independent uniform sign under every law. With counting measure, take $\vf(Z,U)=(\mathbf{1}_{\{Z=0\}},\mathbf{1}_{\{Z=1\}},U)^\top$. Every true logit depends only on $Z$ and hence is exactly representable. The first two features span the constant direction. The last is orthogonal to them in every curvature matrix because the sign has zero mean.

For each path initially set the probability of $Z=0$ to $1-\epsilon^2$ at all nodes before $k$ and to $\epsilon^2$ at all nodes from $k$ onward. Modify only candidate $m_\star$ at node $i$. If $i=k$, replace $\epsilon^2$ by $\epsilon$. If $i=k-1$, replace $1-\epsilon^2$ by $1-\epsilon$. These are interior modifications. Thus all paths still share their endpoints and all probabilities stay positive.

\paragraph{Curvature along the sign.}
For probabilities $a$ and $b$ of $Z=0$ at neighboring nodes, the sign block is the scalar
$H(a,b)+H(1-a,1-b)$, since $U^2=1$. In the case $i=k$, the probabilities at interval $k$ for $D$ are $1-\epsilon^2$ and $z=b_i\epsilon+(1-b_i)\epsilon^2$. The sign block is $H(1-\epsilon^2,z)+H(\epsilon^2,1-z)=b_i\epsilon+O(\epsilon^2)$. The reflected case interchanges the two states and reverses the interval, giving the same expression. All other intervals have sign block tending to $1/2$. Under the oracle choice of candidate $m_\star$ at node $i$, the corresponding critical block is $\epsilon+O(\epsilon^2)$.

\paragraph{Approaching the bound.}
Choose the oracle interval weights to be $\sqrt{\epsilon}$ away from $k$ and $1-(J-1)\sqrt{\epsilon}$ at $k$. Along the third coordinate vector $\ve_3$, \cref{eq:matrix} is a scalar inverse sum. For $D$ the noncritical inverse terms stay bounded, so $\ve_3^\top\mS_D \ve_3=\omega_k b_i\epsilon+O(\epsilon^2)$, including the case $b_i=0$. For the oracle the noncritical terms total $O(\epsilon^{-1/2})$, giving $\ve_3^\top\mS_{D'}\ve_3=\epsilon(1+O(\sqrt{\epsilon}))$. The ratio tends to $\omega_k b_i=c$. This upper bound on the infimum matches the lower bound.

\paragraph{Maximizing the guarantee.}
With $M$ choices, every interval touches an interior node, so $c\leq\min_j\omega_j/M\leq1/(MJ)$. Uniform choices attain equality. Conversely, equality requires $\omega_j=1/J$ for all $j$ and $b_j=1/M$ at every interior node. Since the $M$ shares sum to one, each equals the minimum.

For unequal counts let $d_j=\max(M_{j-1},M_j)$. Then $c\le\omega_j/d_j$ for all $j$, whence $c\sum_j d_j\le1$. Uniform node shares and $\omega_j=d_j/\sum_i d_i$ attain equality. Finally, fixing the same interval weights for both designs in the lower-bound argument permits cancellation of $\omega_j$ and gives the path-only factor $1/M$. This proves the stated allocation guarantees.
\end{proof}

\subsection{What equal weights measure in continuous time}
\label{app:clock}
The nodes $t_j=\tau(j/J)$ are uniformly spaced in the index variable $u$, so all intervals have duration $1/J$ in the proof below.

\begin{proof}[Proof of \cref{prop:continuum-unification}]
We expand the excess risk symmetrically around each interval midpoint, then use midpoint quadrature. Suppose that outside a single $\mu$-null set, $\log\rho_u$ is $C^3$ and $g(u,\cdot)$ is $C^2$ in $u$ on $[0,1]$, with one-sided derivatives at the endpoints. Assume uniform bounds on the first three log-density derivatives, on $g$ and on its first two derivatives, and joint measurability. If $K$ bounds the first log-density derivative, integration gives $\rho_u\leq e^K\rho_0$. The same integrable envelope, up to a constant, dominates both derivatives of $\rho_u$.

Write $\Delta=1/J$, $v=(j-1/2)\Delta$ and $s_v=\partial_v\log\rho_v$. At each query let $a=\rho_{v-\Delta/2}$ and $b=\rho_{v+\Delta/2}$. The midpoint expansion cancels even powers in the log difference and odd powers in the density sum. Hence $z^\star=\log(b/a)=\Delta s_v+O(\Delta^3)$ and $a+b=2\rho_v+O(\rho_0\Delta^2)$. Both $z^\star$ and $z=\Delta g(v,\cdot)$ are $O(\Delta)$. For any point $\xi$ between the two, $\sigmoid(\xi)\sigmoid(-\xi)=1/4+O(\Delta^2)$ by evenness and a bounded second derivative near zero. Since $l'(z^\star)=0$ by \cref{app:id}, Taylor's theorem yields the following expansion of the excess risk density.
\[
 l(z)-l(z^\star)=\tfrac12 l''(\xi)(z-z^\star)^2
   =\frac{\Delta^2}{4}\rho_v(g(v,\cdot)-s_v)^2+O(\rho_0\Delta^4).
\]
The last bound is uniform in $j$ and dominated after integration. The function $u\mapsto\E_{\rho_u}(g-s_u)^2$ has bounded second derivative by the same envelope and dominated differentiation. Averaging the local expansions with weights $\Delta$, dividing by $\Delta^2$, and applying the midpoint rule gives \cref{eq:clock} with error $O(J^{-2})$.

For an increasing $C^1$ clock with $\tau'(u)>0$ on $(0,1)$, the chain rule gives $\partial_u\log\rho_u=\tau'(u)\partial_t\log r_t$. With the specified $g$, the substitution $dt=\tau'(u)du$ leaves a single factor of $\tau'(u)$. The clock $(1-\cos(\pi u))/2$ has derivative $\pi\sqrt{t(1-t)}$ in physical time. This yields the weight stated in the text.
\end{proof}

\subsection{From finite chord losses to the original target error}
\label{app:joint-risk}
\begin{proof}[Proof of \cref{thm:flagship-calibration}]
We lower-bound the excess loss by a local quadratic form, minimize over redistributions of its endpoint perturbation, and then return to the original observation.

\paragraph{Finite changes in a logit.}
For an interval and a fixed observation, use the risk density $l$ of \cref{app:id}. Its minimizer is $z^\star$ and $l''(z)>0$. Since $(\log l''(z))'=1-2\sigmoid(z)$ has magnitude at most one, a displacement $e$ with $|e|\le B_0$ satisfies $l''(z^\star+se)\ge e^{-sB_0}l''(z^\star)$ for $0\le s\le1$. Taylor's formula with integral remainder gives
\[
 l(z^\star+e)-l(z^\star)
 = e^2\int_0^1(1-s)l''(z^\star+se)\,ds
 \geq \nu(B_0)e^2 l''(z^\star).
\]
The function $\nu$ is positive, with $\nu(0)=1/2$ and $\nu(b)=(b-1+\exp(-b))/b^2$ for $b>0$. The second moments of $\vf$ ensure integrability. Substitute $e=\vd_j^\top\vf$, integrate over the common measure, and sum over the positively weighted intervals. For $\vv=\sum_j\vd_j$, the definition of the profiled curvature gives
\[
 \gE_D\geq \nu(B_0)\sum_j\omega_j\vd_j^\top\mF_j\vd_j
                \geq \nu(B_0)\vv^\top\mS_D\vv .
\]

\paragraph{Bounding the endpoint error.}
By telescoping, $\widehat\ell(Z)-\ell_Z(Z)=\vv^\top\vf(Z)$ almost surely. Thus the squared target error on represented data equals $\vv^\top\mC\vv$, bounded by $\kappa(D)\gE_D/\nu(B_0)$. The triangle inequality in $L^2(P)$ adds the compression discrepancy $\Delta_{\gT}$ to the square root of this bound. Finally, \cref{prop:sharp} implies $\mS_D\succeq\gC(D)\mS_{D'}$, so $\kappa(D)\le\kappa(D')/\gC(D)$. This is the claimed error bound in \cref{eq:joint-risk} for every admissible comparison design.
\end{proof}

\subsection{Complementary switch times}
\label{app:switch}
Consider two states with endpoint probabilities $q=(1-\delta,\delta)$ and $p=(\delta,1-\delta)$, where $0<\delta<1/2$. Path $k$ stays at $q$ until interval $k$ and then switches to $p$. Take all $J$ possible switch times, equal interval weights and the two state indicators as features. The uniform pool gives the linear sequence $\bar r_j=(1-j/J)q+(j/J)p$.

Let $\lambda_{\min}$ denote the smallest eigenvalue. For this library,
\begin{equation}
 \lim_{\delta\downarrow0}
 \frac{\lambda_{\min}(\bar{\mS})}{\max_k\lambda_{\min}(\mS_k)}
 =2\left\lceil\frac{J+1}{2}\right\rceil-1 .
 \label{eq:switch}
\end{equation}
At eight intervals this factor tends to nine. Each individual path sees the full jump in one comparison. Pooling spreads the jump over the grid, increasing curvature in the least constrained direction (\cref{fig:switch}).

\begin{proof}[Proof of \cref{eq:switch}]
We compute both weakest eigenvalues by using the two indicator features to diagonalize every block. For a state whose node probabilities are $z_0,\ldots,z_J$, the inverse of the corresponding entry of $\mS$ is
\[
 J\sum_{j=1}^J(1/z_{j-1}+1/z_j)
   =J\left(1/z_0+1/z_J+2\sum_{j=1}^{J-1}1/z_j\right).
\]
For path $k$, the multiplicities of the small probability $\delta$ in the two coordinates are $2k-1$ and $2(J-k)+1$. The larger multiplicity determines the smaller eigenvalue. Centering the switch minimizes this maximum at $d=2\lceil(J+1)/2\rceil-1$. The best single-path minimum eigenvalue is consequently
\[
 \left[J\left(d/\delta+(2J-d)/(1-\delta)\right)\right]^{-1}.
\]
Under uniform pooling the two sequences are reflections. Each interior probability tends to a positive value as $\delta\downarrow0$ for fixed $J$. Only one endpoint contributes a $1/\delta$ term to each coordinate. Hence $\lambda_{\min}(\bar{\mS})\sim\delta/J$, so the ratio to the largest single-path minimum eigenvalue converges to $d$, as claimed in \cref{eq:switch}.
\end{proof}

\Needspace{11\baselineskip}
\section{Implementation and Data}
\label{app:impl}
\subsection{The fixed path library}
\label{app:design}
We use the five fixed interpolation schedules specified in Appendix B.1 of \citet{chen2026minpv}. All start from independent draws of a source vector and a target vector. We add independent centered Gaussian perturbations of standard deviation 0.001 to each endpoint once per training batch and share those endpoints across schedules. The intermediate input is $\alpha(t)\tilde\rvx_Q+\beta(t)\tilde\rvx_P$. With $u_j=j/8$, $t_j=(1-\cos(\pi u_j))/2$ and $s=0.008$, write $c(t)=\cos(\pi(t+s)/(2(1+s)))/\cos(\pi s/(2(1+s)))$. The seven interior nodes use the following coefficients. The two outer nodes use their respective input vectors directly, including for the finite VP-SDE schedule whose analytic first coefficient is $e^{-5.025}$ at $t=1$.
\begin{center}
\begin{tabular}{@{}lcc@{}}
\toprule
Schedule & $\alpha(t)$ & $\beta(t)$ \\
\midrule
Trigonometric & $\cos(\pi t/2)$ & $\sin(\pi t/2)$ \\
Linear & $1-t$ & $t$\\
VP-SDE & $e^{-4.975t^2-0.05t}$ & $\sqrt{1-\alpha(t)^2}$\\
Cosine & $\sqrt{c(t)}$ & $\sqrt{1-c(t)}$\\
F\"ollmer & $\sqrt{1-t^2}$ & $t$\\
\bottomrule
\end{tabular}
\end{center}

\begin{figure}[ht]
\centering
\includegraphics[width=\linewidth]{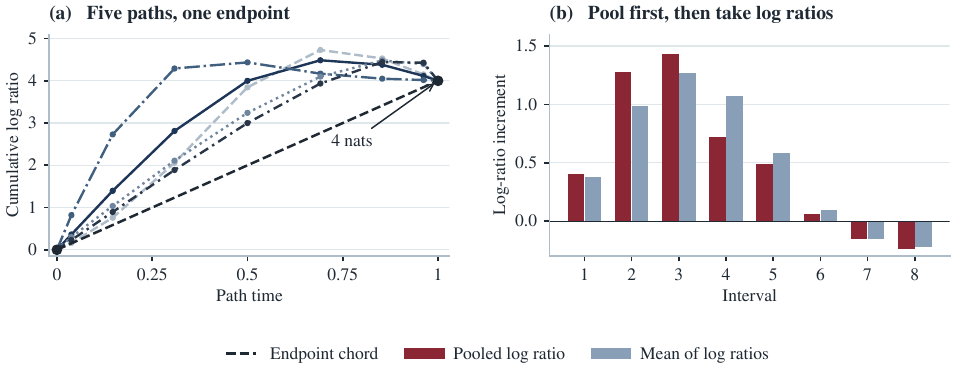}
\caption{\textbf{The endpoint is fixed, the intermediate comparisons are free.}
(a) Five schedules connect unit-variance Gaussians with means $-2$ and $2$. At $x=1$, each cumulative log ratio ends at four nats. The solid curve uses the trigonometric schedule. The other curves use linear (dashed), VP-SDE (dash-dotted), cosine (dotted) and F\"ollmer (long dash-dot) schedules. Dots mark the nine nodes. (b) Mixing the node densities before taking ratios gives different increments from averaging the five log ratios. Both sets of increments sum to four. The pooled chord loss targets the red bars directly. \Cref{app:design} gives the construction.}
\label{fig:chords}
\end{figure}

\paragraph{Reading \cref{fig:chords}.}
For independent scalar Gaussian endpoints with means $-2,2$ and unit variances, each schedule gives mean $2(\beta-\alpha)$ and variance $\alpha^2+\beta^2$ before training perturbations. The illustration evaluates the five exact Gaussian densities at $x=1$. If $C_{mj}=\log p_{mj}(1)-\log q(1)$, then the pooled cumulative change is $\log(\sum_m e^{C_{mj}}/5)$. Successive differences give the pooled bars. The other bars use differences of $\sum_m C_{mj}/5$. Both sums equal $\ell(1)=4$.

\subsection{Implementation and resource matching}
\label{app:fit}
The backbone in \cref{tab:joint} has three SiLU layers and a linear output, all width 64. Input width $d$ gives $(d+1)64+3(64+1)64$ parameters. Shared TRE and \ours{} fold eight heads into one at inference, adding $7(64+1)=455$ training coefficients over NCE. For 128 pairs they process 1,152 inputs per update versus 256 for NCE. \Cref{app:scores} covers score models.

We sample 128 pairs with replacement. In MoP a random permutation gives each schedule 25 or 26 pairs. Rotating the remainder assigns 128 pairs per path every five updates, matching uniform sampling in expectation at fixed parameters. We perturb training endpoints and evaluate unperturbed queries.

We run Adam on CPU at $10^{-3}$ for 400 updates and $10^{-4}$ for 200. We sum the two logistic terms per interval and set $\omega_j=1/8$ or $\omega_j=h_j^{-1}/\sum_k h_k^{-1}$. Both sum to one. For every interval fit, including Shared TRE, the global norm limit $\lambda=5/\sum_k h_k^{-1}\approx0.053315$ retains the clipping scale of the unnormalized inverse-duration sum. Direct endpoint and score fits use 5. NCE sums both domain means. We select the first minimum of balanced validation log loss on raw logits every 50 steps, with 11 extra checks for \cref{tab:selectioneeg}. We verify split fingerprints, validation minima and folded predictions.

\paragraph{Timing protocol.}
We time single standardized EEG windows on one Apple M5 CPU thread. Each call returns the log ratio after model evaluation and 5\% prediction smoothing. For \ours{} it also includes TT-SVD, reconstruction and mean correction. We exclude spectral extraction, common standardization, fitting and loading. We fold the interval heads once before timing. Neural models use float32 in PyTorch 2.8 and classical estimators use float64 in NumPy 2.0 and SciPy 1.13. For each of the 48 combinations of task, group and draw, we randomize method order and use the same windows across methods. After seven warm-up calls, we take the median of 31 calls on distinct held-out windows. We average these medians over draws within each group and then over groups within each task (\cref{tab:selectioncost}).

\subsection{CIFAR-10 selection shifts}
\label{app:selection}
We fit a convolutional classifier on 20,000 training images from CIFAR-10 \citep{cifar} with seed 261226. Three convolutional blocks of widths 32, 64 and 96 each contain two $3\times3$ convolutions with batch normalization and ReLU followed by max pooling. A $1\times1$ convolution and batch normalization give a $4\times4\times64$ tensor. The classifier averages this map spatially and applies a linear classification layer. We use AdamW with learning rate 0.003, weight decay 0.001, batch size 256 and a cosine schedule over 20 epochs, with random horizontal flips and reflected padding followed by random crops. Ratio estimators receive the flattened frozen map.

We estimate margin quartiles on 2,000 separate training images. Ordering strata by increasing logit margin gives source masses $q^{\rm I}=(0.003,0.009,0.088,0.900)$ and $q^{\rm II}=(0.0001,0.0009,0.039,0.960)$. The target masses reverse the order in each case. The design draws a stratum and then an image from its conditional law. For stratum $k$ the reference log ratio is $\log(p_k/q_k)$, and the harmonic overlap is $\sum_k 2p_kq_k/(p_k+q_k)$. We use the remaining training pool and the official test pool as samples of the same conditional laws. Each split contains 2,400 training and 400 validation images per domain, 3,600 source calibration examples and 1,800 target test examples. Images may recur across seeds 17101--17105.

\subsection{Image representations and controls}
\label{app:representations}
\paragraph{TT implementation.}
For each feature map, unfold to $4\times256$ and keep two singular directions. Reshape the retained singular values times the right singular vectors to $8\times64$ and truncate to rank three. Reshaping the two left factors gives cores of sizes $4\times2$ and $2\times4\times3$. The final core has shape $3\times64$. The correction in \cref{eq:protected} adds 64 scalars. The matrix control truncates the $16\times64$ unfolding to rank three and restores means in the same way. Its representation has $16\cdot3+3\cdot64+64=304$ scalars. These counts measure storage. The backbone processes all 1,024 decoded values. In the audit, we use the saved linear layer to recover logits for both sets of maps, then apply the same fixed stratum thresholds.

\paragraph{Controlled removal of components.}
All variants use the same base images, minibatch indices, learning-rate schedule and validation criterion within each split. The eight-head control applies binary logistic loss to the summed logit on the two endpoints. Its coefficients start at the same values as the interval fit. We compare this fit with single-head NCE on raw and corrected TT maps. Both endpoint objectives sum the two domain averages. The inverse-duration control reweights the same rows. We use unrounded means for reductions and count wins by split.

\subsection{EEG synchrony and recorded segments}
\label{app:synchrony}
For the semi-synthetic task we use the EEG Motor Movement/Imagery data \citep{mne_eegbci,schalk2004} from subjects 1--6, runs 4, 8 and 12. We extract two-second windows beginning 0.5 seconds after a T1 or T2 event and standardize each channel within each event. We average covariance matrices shrunk by 0.1 toward the identity. Whitening the two groups of 32 channels gives a cross block whose leading four left and right singular vectors define the coupling directions. The matrix $\mK$ retains those directions with singular values $\rho$, setting the remaining singular values to zero.

The latent source is standard normal in 64 dimensions. The centered Gaussian target has covariance $\mSigma$ with two identity diagonal blocks and off-diagonal blocks $\mK$ and $\mK^\top$. Each coordinate undergoes the same strictly increasing transform in both domains. We interpolate empirical EEG quantiles with a monotone cubic interpolant and affine Gaussian-score tails. This shared invertible map preserves the density ratio \citep{choi2021features}. The reference log ratio at latent coordinate $\vz$ is $-\tfrac12\log\det\mSigma-\tfrac12\vz^\top(\mSigma^{-1}-\mI_{64})\vz$.
We use 10,000 training, 2,000 validation and 65,536 evaluation draws per endpoint for each of seeds 0--4. Both endpoints use independent draws. The overlap estimate is $2\E_P[\sigmoid(-\ell)]$ computed by averaging over target queries. Empirical log-ratio error is evaluated at the observed, transformed vectors.

For the UCI EEG recordings \citep{ucieeg}, class 2 is the target and class 5 the source. Each recording yields 23 segments of length 178. For seeds 0--4, we assign 140 recordings to training, 30 to validation and 30 to testing. The two-stage group shuffle first holds out 30\% of recordings and then divides that subset in half using the seed incremented by one. Training data determine numeric medians and standardization parameters. AUROC uses all held-out segments. The balanced log loss is
$\tfrac12(\E_{Q}\softplus(\widehat\ell)+\E_{P}\softplus(-\widehat\ell))$ using within-class means. Recordings never cross partitions.

\paragraph{Spectral tensor.}
A periodic Hann window of length 26 and a stride of eight produce 20 overlapping frames from 178 samples. For each frame we take the squared magnitude of the real Fourier transform, floor it at $10^{-10}$ and take its base-ten logarithm. We standardize each of the 14 bins using training segments and windows from both domains. The first two tensor axes group consecutive frames into four blocks of five. The last axis indexes frequency. Ranks $(2,3)$ give $8+30+42+14=94$ stored coefficients including the correction. The network receives 280 decoded values. The correction preserves the temporal average of each log power bin.

We explored this representation after evaluating a delay embedding on the same splits. \Cref{app:eegcontrols} gives the time-domain results and matched spectral controls. The five splits are shared across these analyses.

\subsection{Weighted prediction sets}
\label{app:cp}
For each query let $w_*=\exp(\widehat\ell(\vx_*))$ and let $w_i$ denote the corresponding calibration weights. We use weighted split conformal prediction \citep{cp}. For calibration scores $s_i$, take the smallest $t$ satisfying $\sum_{i:s_i\le t}w_i\ge 0.9(\sum_i w_i+w_*)$. When the threshold exceeds all finite calibration scores we assign $+\infty$. We include each candidate class with score at most the threshold. We evaluate negative log probability (NLL) and a randomized adaptive prediction set score (APS) \citep{romano2020}. For probabilities sorted in descending order, the APS score of the class at rank $k$ is $\sum_{i\le k}p_{(i)}-U p_{(k)}$ with one uniform draw $U$ shared across the classes of an image.

We keep the predictor, fitted ratios and target observations fixed for each split. We redraw the calibration set 100 times from source images unused for ratio fitting or validation. The estimators share the calibration draws and the random variables used in APS. \Cref{tab:sets} first averages over these draws within a split and then averages the five split means. The target coverage is 90\%. The full-set rate measures how often the prediction contains all ten classes.

\clearpage
\subsection{Controlled selection on recorded EEG}
\label{app:selectioneeg}
We construct a target population of real windows and simulate a review queue that oversamples particular spectral patterns. The sampling law gives a reference ratio for each window before compression. A second evaluation asks how closely the estimated weights recover a measured quantity in the target population.

\paragraph{Sleep-EDF.}
We use two nights from each of 16 participants in Sleep-EDF Expanded \citep{sleep_edf,pollard2026physionet}. We exclude the four participants used to explore the selection rules. Each 30-second stage-2 epoch supplies 14 four-second Hamming windows at a two-second stride. We integrate spectral power between successive cutoffs $0.5,4,8,12,16,30$ Hz on Fpz--Cz and Pz--Oz. The input contains the base-ten log powers in time, band and electrode order.

Let $A_{tc},S_{tc},B_{tc}$ be the powers in the 8--12, 12--16 and 16--30 Hz bands at time $t$ on lead $c$. Define $u_t$ as the mean over leads of $\log_{10}[S_{tc}/(A_{tc}+B_{tc})]$. The transient score is $\max_t u_t-\operatorname{median}_t u_t$. For the mean-spectrum score, we first take the geometric mean over time of each band power on each lead, then compute the same log contrast and average over leads. The two settings use identical windows and target queries.

\paragraph{Helsinki.}
We use the first 16 neonatal EEG records in numerical order \citep{stevenson2018helsinki,stevenson2019neonatal}. We split each recording into disjoint 16-second windows and discard incomplete windows and those with a constant bipolar lead in any two-second frame. The eight derivations are Fp1--C3, C3--O1, Fp1--T3, T3--O1, Fp2--C4, C4--O2, Fp2--T4 and T4--O2. Two-second Hann frames with one-second stride give 15 spectra. We sum the spectral density over half-open bands with cutoffs $0.5,2,4,6,8,12$ Hz and multiply by the frequency spacing.

For each interior band, subtract the average of its two neighbors' log powers from its log power on the same lead. Average this contrast over nine consecutive frames, then average the two largest lead values. The maximum over bands and starting frames defines the score. The rule uses no seizure annotations.

\paragraph{Sampling law.}
Within each participant group, $P$ is uniform over the $N$ eligible windows. For a score of ascending rank $k$ let $v=(k-1/2)/N$ and $a(x)=\sigmoid((v-0.95)/0.01)$. We define
\[
 g(x)=\frac{Q(x)}{P(x)}=0.05+0.95\,\frac{a(x)}{\E_P[a(X)]},
 \qquad \ell_X(x)=-\log g(x).
\]
The ranks and normalization use the full finite population and are hidden from the estimators. The three tasks match the distribution of true log ratios up to the resolution of the rank grid. The overlap coefficient $\E_P[\min(1,g)]$ is 0.135 and the harmonic overlap $\E_P[2g/(1+g)]$ is 0.239 to three decimals.

\paragraph{Partition and sampling.}
We take consecutive blocks of 12 eligible windows within each recording and omit the last window of each complete block as a buffer. We compute ranks after this exclusion. For each five blocks we randomly permute three training assignments, one validation assignment and one test assignment. A partial cycle takes the corresponding prefix. Within a training or validation block, we assign a window to the target sample with probability $c$ or the source sample with probability $cg(x)$, with $c=1/(1+\max g)$. These events are mutually exclusive. The remaining windows in these blocks are unused. Every test window contributes to P-logMSE.

We standardize each band and lead over both training endpoints and time, then apply MP-TT only for \ours{}. In addition to the schedule in \cref{app:fit}, we validate at steps 1, 2 and every five steps from 5 through 45. Selection uses the balanced domain log loss before prediction smoothing. The two additional baselines are logistic regression with equal class weights and a Gaussian log ratio with separate covariances and a diagonal penalty of 0.1 in standardized units.

\paragraph{Group sizes and replication.}
After removing the buffers, Sleep-EDF contributes 13,205 epochs and Helsinki contributes 4,942 windows. The groups in \cref{tab:selectiongroups} use seed $29010+j$ for Sleep-EDF and $29110+j$ for Helsinki, where $j$ counts from zero within each block of four groups. For the two additional draws we add 1,000 and 2,000 to the seed and repeat endpoint sampling within the fixed training and validation blocks. The number of training observations per endpoint ranges from 7 to 36 in Helsinki. One validation sample contains a single window.

\paragraph{What the comparison measures.}
The two Sleep-EDF rules give different sampling probabilities to the same epochs. This separates the effect of selecting a short-lived spectral peak from that of selecting a high average contrast at a matched degree of overlap. Helsinki changes both the input and the rule. Our task measures recovery of a sampling ratio on observed EEG. It does not assume a change in disease prevalence or a clinical review policy.

\clearpage
\subsection{Target averages from selected EEG windows}
\label{app:selectiondetails}
For a test record with $n$ windows and values $y_i$, the target is the uniform average. We evaluate the average that would result from preferential sampling and subsequent reweighting. The contribution of window $i$ to the selected distribution is proportional to $g_i=g(x_i)$. We compute
\[
 \left|\frac{\sum_i g_i\widehat r_{\eta}(x_i)y_i}
                   {\sum_i g_i\widehat r_{\eta}(x_i)}
        -\frac{1}{n}\sum_i y_i\right|.
\]
This sums over the selected law on the test windows without a further random draw. The evaluator uses $g_i$ only to form that law. The unsmoothed true ratio $1/g_i$ recovers the uniform average exactly.

For Sleep-EDF, $y_i$ is 12--16 Hz power as a fraction of 0.5--30 Hz power. We average powers over the frames of each epoch, compute the fraction separately for each lead and average the two fractions. We first take the absolute error per night. In Helsinki, $y_i$ is the fraction of seconds in the window marked as seizures by at least two of three experts \citep{stevenson2019neonatal}. We take the absolute error per infant. Eight of the 16 infants have at least one such second in the test blocks. Every estimator gives zero error on the other eight records. We multiply the fractions by 100 to report percentage points.

\paragraph{Reference without weighting.}
Setting every weight to one yields mean absolute errors of 1.0183 and 2.5678 percentage points for transient and mean-spectrum selection, respectively, and 7.2580 points in Helsinki. Using \ours{} reduces the latter two errors to 1.0660 and 6.4728 points. For transient selection the corresponding error is 1.0360 points. Thus the reduction in log-ratio error on this task does not imply a reduction in error for relative $\sigma$ power.

\paragraph{What the outcomes measure.}
The relative power fraction can be computed directly from the target spectra. Here it measures how well reweighting restores a spectral average. The score used for sampling contrasts three bands, whereas the outcome uses all five. In Helsinki, the seizure fraction is an independently annotated outcome. Integrating over the test windows removes the sampling variation of a finite review queue.

\subsection{Notation summary}
\label{app:notation}
\begin{notation}[H]
\centering
\caption{Symbols for the input, local comparisons and endpoint guarantee.}
\label{tab:notation}
\footnotesize
\begin{tabularx}{\linewidth}{@{}lX@{}}
\toprule
Symbol & Meaning\\
\midrule
$Q,P,\ell_X$ & Source and target laws of $X$ and the original log density ratio\\
$X,T(X),\gT(X)$ & Feature tensor, TT reconstruction and mean-corrected reconstruction\\
$H,W,C,k_1,k_2$ & Spatial dimensions, channel count and TT ranks\\
$Z,\vx,\rvx_j$ & Represented observation, vectorized query and random draw from node $j$\\
$q,p,\ell_Z$ & Source and target densities and log ratio on the represented space\\
\midrule
$M,J,t_j,h_j$ & Numbers of paths and intervals, node time and interval duration\\
$p_{mj},r_j$ & Candidate density and pooled density at node $j$\\
$\pi_{jm},\omega_j,D$ & Path share, interval weight and allocation of both resources\\
$G_j,a,\Phi_j$ & Interval logit, endpoint sum and pinned residual potential\\
$\vh_\psi,\vw_j,c_j$ & Shared network, affine head vector and intercept\\
$\gB_Q,\gB_P,\gI_m$ & Encoded source and target banks and interpolation for schedule $m$\\
$X_j,H_j,B$ & Batch at node $j$, its shared features and the number of paired rows\\
$\theta,\widehat{\gL},\lambda$ & Trainable parameters, empirical interval loss and gradient norm limit\\
\midrule
$\vf,\vd_j,\vv$ & Feature map, interval perturbation and endpoint perturbation\\
$\mF_j,\mS_D$ & Local logistic curvature and profiled endpoint curvature\\
$b_j,\gC(D)$ & Smallest path share at node $j$ and worst-case relative guarantee\\
$\mC,\kappa(D)$ & Target second moment and largest error per unit of curvature\\
$\Delta_{\gT},\gE_D$ & Compression discrepancy and excess interval loss\\
\bottomrule
\end{tabularx}
\end{notation}

\clearpage
\subsection{Controlled changes in EEG synchrony}
\label{app:dependence}
\begin{figure}[!ht]
\centering
\includegraphics[width=\linewidth]{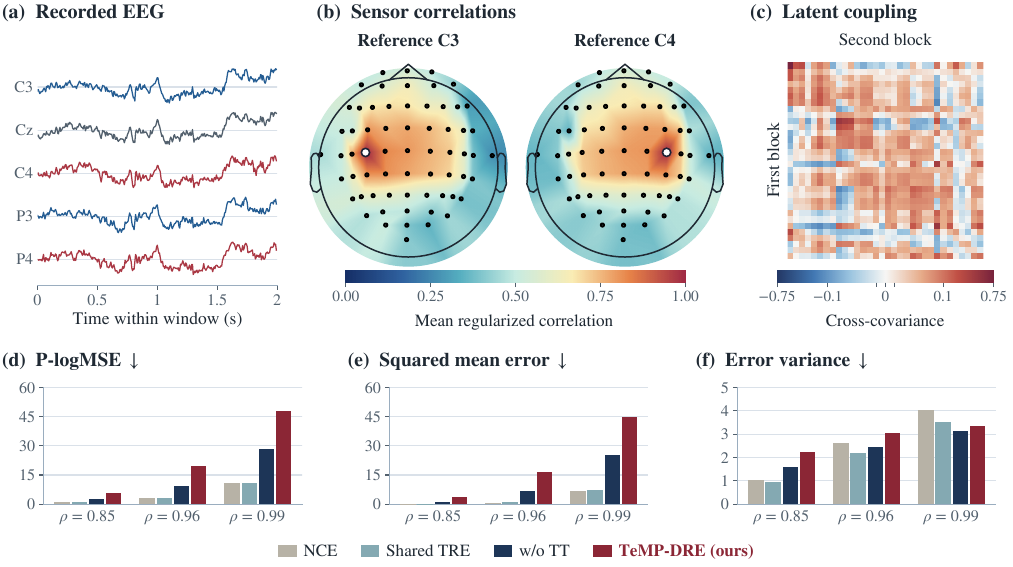}
\caption{\textbf{From motor imagery recordings to a controlled dependence shift.} (a) Five standardized channels from one two-second window, offset vertically. (b) Mean regularized correlations with C3 and C4 (white markers) over 270 windows. (c) Latent cross-covariance $\mK$ at $\rho=0.96$ after whitening and rank-four truncation. (d--f) P-logMSE and its two additive components for each latent correlation. Lower bars indicate smaller contributions to the error.}
\label{fig:spatial}
\end{figure}

\Cref{fig:spatial} contrasts recorded correlations with the simulated coupling in \cref{app:synchrony}. The mean correlation between C3 and C4 is 0.721. In the model, $\rho$ sets the four nonzero singular values of the whitened cross block. For $\rho=0.85,0.96,0.99$, harmonic overlap is 0.279, 0.058 and 0.008, respectively.

For \ours{}, we reshape each group of 32 coordinates in stored order to $8\times4$, stack the groups on the last axis and use ranks $(2,2)$. We restore the input order after decoding. The scalp maps use the electrode locations.

NCE and Shared TRE lead at all three correlations (\cref{tab:synchrony}). At $\rho=0.99$, P-logMSE rises from 10.80 for Shared TRE to 28.24 for \mbox{w/o TT} and 47.98 for \ours{}. The corresponding squared mean errors are 7.28, 25.10 and 44.63. The change in offset accounts for most of the difference. We average the two components over splits.

\begin{table}[!ht]
\centering
\caption{\textbf{EEG synchrony with known density ratios.} P-logMSE ($\downarrow$), mean $\pm$ sample standard deviation across five paired splits of the semi-synthetic data. All methods use the same 64 coordinates.}
\label{tab:synchrony}
\footnotesize\setlength{\tabcolsep}{6pt}
\begin{tabular*}{\linewidth}{@{\extracolsep{\fill}}lrrr@{}}
\toprule
Estimator & $\rho=0.85$ & $\rho=0.96$ & $\rho=0.99$\\
\midrule
KLIEP & $9.48\pm0.05$ & $29.67\pm0.12$ & $65.38\pm0.19$ \\
uLSIF & $9.49\pm0.05$ & $29.67\pm0.10$ & $65.39\pm0.17$ \\
\midrule
NCE & $\mathbf{1.06}\pm0.06$ & $\mathbf{3.07}\pm0.14$ & $\mathbf{10.67}\pm0.72$ \\
Shared TRE & $\underline{1.11}\pm0.05$ & $\underline{3.37}\pm0.24$ & $\underline{10.80}\pm1.05$ \\
\midrule
DRE-$\infty$ & $9.46\pm0.13$ & $29.57\pm0.34$ & $65.35\pm0.56$ \\
D$^3$RE & $9.48\pm0.15$ & $29.43\pm0.55$ & $64.96\pm1.03$ \\
ISA-DRE & $9.05\pm0.74$ & $29.04\pm1.88$ & $64.42\pm3.09$ \\
OS-DRE & $9.51\pm0.09$ & $29.73\pm0.19$ & $65.48\pm0.29$ \\
\midrule
w/o TT & $2.67\pm0.64$ & $9.17\pm0.30$ & $28.24\pm0.83$ \\
\midrule
\oursrow & $5.87\pm0.35$ & $19.56\pm0.46$ & $47.98\pm0.64$
\\
\bottomrule
\end{tabular*}
\end{table}

\clearpage
\section{Additional Experiments and Diagnostics}
\label{app:experiments}
\subsection{An image through the three stages}
\label{app:example}
\begin{figure}[htbp]
\centering
\includegraphics[width=\linewidth]{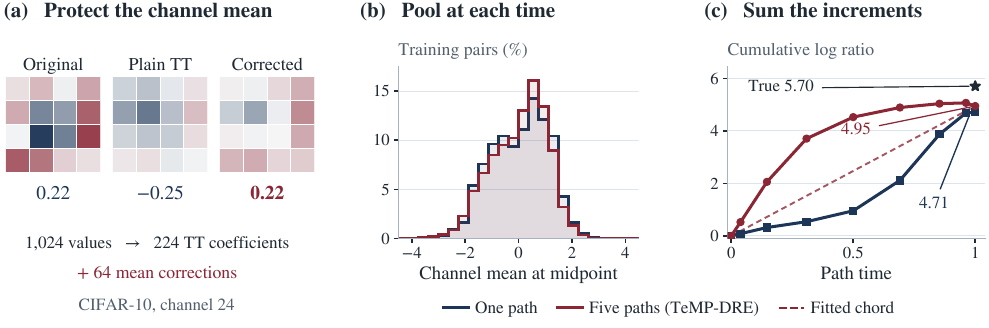}
\caption{\textbf{Single and pooled fits on one image.}
(a) For a held-out CIFAR-10 image \citep{cifar}, ordinary TT truncation changes the mean of channel 24 from $0.22$ to $-0.25$. (b) Pooling five schedules \citep{chen2026minpv} changes the distribution of that channel mean at the midpoint. (c) At the same image, a trigonometric path and the pool give cumulative logits of 0.96 and 4.52 at the midpoint of the path. The fitted sums are 4.71 and 4.95 for a true log ratio of 5.70. The dashed chord has slope 4.95. Both use the same corrected TT.}
\label{fig:measured}
\end{figure}

\Cref{fig:estimator,fig:measured} follow the first target image of Selection I, split 17101. We show channel 24 because plain TT changes its mean the most. For the midpoint histograms we randomly pair the 2,400 training examples from each domain using seed 17101, evaluate each schedule on those same pairs before perturbation and bin channel means at width 0.375. Each schedule contributes one fifth of the mixture. Training samples one schedule per pair.

\subsection{Tensor representation ablations}
\label{app:variants}
\Cref{tab:variants} fixes the five paths and eight equally weighted local comparisons. Correcting channel means improves plain TT on four of five splits in each setting. MP-TT also improves on the rank-three matrix approximation with 288 coefficients versus 304. Both methods restore the same channel means and retain spatial variation.

\subsection{Path mixtures and local supervision}
\label{app:controls}
We isolate the effect of mixing by fitting each of the five schedules separately on the original feature maps with the same local loss (\cref{tab:library}). VP-SDE gives the smallest mean error in Selection I and the mixture in Selection II. Relative to the trigonometric path, the mixture improves three of five splits in Selection I and two of five in Selection II. With the corrected TT it improves four of five in each setting (\cref{tab:factorial}).

\begin{table}[!ht]
\centering
\begin{minipage}[t]{.486\linewidth}
\centering
\caption{\textbf{Spatial maps at fixed paths.} P-logMSE ($\downarrow$) over five splits, mean $\pm$ sample standard deviation.}
\label{tab:variants}
\footnotesize\setlength{\tabcolsep}{2.4pt}
\begin{tabularx}{\linewidth}{@{}>{\raggedright\arraybackslash}Xrr@{}}
\toprule
Representation & Selection I & Selection II\\
\midrule
Original map & $7.47\pm0.99$ & $18.74\pm3.31$ \\
Plain TT & $\underline{5.31}\pm0.91$ & $\underline{12.51}\pm2.48$ \\
Matrix SVD & $5.56\pm1.03$ & $13.86\pm4.70$ \\
\midrule
\rowcolor{oursbg}MP-TT & $\mathbf{5.05}\pm0.73$ & $\mathbf{11.00}\pm2.48$
\\
\bottomrule
\end{tabularx}
\end{minipage}\hfill
\begin{minipage}[t]{.486\linewidth}
\centering
\caption{\textbf{Paths at fixed representation.} P-logMSE ($\downarrow$) on the same splits with raw maps and equal weights.}
\label{tab:library}
\footnotesize\setlength{\tabcolsep}{2.4pt}
\begin{tabularx}{\linewidth}{@{}>{\raggedright\arraybackslash}Xrr@{}}
\toprule
Schedule & Selection I & Selection II\\
\midrule
Trigonometric & $7.71\pm0.62$ & $\underline{18.89}\pm4.33$ \\
Linear & $9.15\pm1.07$ & $23.01\pm3.12$ \\
VP-SDE & $\mathbf{7.01}\pm1.17$ & $20.39\pm6.99$ \\
Cosine & $7.70\pm1.09$ & $20.03\pm4.65$ \\
F\"ollmer & $8.30\pm0.80$ & $21.00\pm5.32$ \\
\midrule
\rowcolor{oursbg}Five-path mixture & $\underline{7.47}\pm0.99$ & $\mathbf{18.74}\pm3.31$
\\
\bottomrule
\end{tabularx}
\end{minipage}
\end{table}

\clearpage
\subsection{Baseline implementations and training budgets}
\label{app:scores}
The two settings in \cref{tab:joint} each use the five seeds from \cref{app:selection}. For each split we verify a common data fingerprint and replay the saved models on the same queries. We give all baselines the original 1,024 features. Only \ours{} applies the corrected TT in the image comparison. The controls in \cref{tab:variants} isolate the effect of that representation.

The UCI, Sleep-EDF and Helsinki inputs have 280, 140 and 600 coordinates. The synchrony task uses 64. Each method sees the same training observations and test queries within a comparison. Neural networks share the initial backbone, endpoint minibatches and perturbations. All use the schedule and validation rule in \cref{app:fit}. The \mbox{w/o TT} variant uses the same eight local heads and mixture as \ours{} and skips the per-sample tensor transform. We refit all external baselines for the spectral inputs, including the time-score and kernel estimators. We set kernel scales from training distances.

\paragraph{Kernel ratios.}
We use up to 100 target training samples as Gaussian kernel centers. Three-fold cross-validation within the training sets selects a bandwidth for KLIEP \citep{sugiyama2007kliep} by target log likelihood and a bandwidth and ridge penalty for uLSIF \citep{kanamori2009} by its least-squares risk. The nine bandwidths multiply the median distance between random training pairs by $2^a$ for $a\in\{-4,-3.5,-3,-2.5,-2,-1,0,1,2\}$. Ridge candidates are $10^{-10},10^{-9},\ldots,10^1$. KLIEP constrains the estimated source mean to one. After truncating negative uLSIF coefficients to zero, we floor both estimated ratios at $10^{-12}$ before taking logs. Of 9,000 queries on each CIFAR-10 task, 0 and 97 KLIEP estimates and 16 and 24 uLSIF estimates reached this floor. We average the five split means.

\paragraph{Time scores.}
The score models reuse the endpoint draws and independent Gaussian perturbations of standard deviation $10^{-3}$ in \cref{app:fit}. With uniform $t$ and unit time weight, we use time score matching \citep{choi2022} on a linear interpolant. For a time-score model $s$ we minimize the expectation of $\tfrac12 s(\rvx_t,t)^2+\partial_t s(\rvx_t,t)+s(\rvx_0,0)-s(\rvx_1,1)$. The partial derivative holds the spatial input fixed. For D$^3$RE we use the independent-pair diffusion bridge \citep{chen2025d3re}, adding Gaussian noise of variance $0.01t(1-t)$ to the linear interpolation of the perturbed endpoints. Both models use a 64-dimensional Fourier time embedding, a scalar head and a 50-point trapezoidal rule. OS-DRE \citep{chen2026osdre} uses the joint score objective with an auxiliary logistic loss and 400 inverse multiquadric radial basis functions. We integrate the basis analytically and use one network evaluation per log-ratio estimate.

\paragraph{Secants.}
We implement ISA-DRE \citep{chen2025isa} with two time inputs and the same conditional Gaussian bridge. For unperturbed endpoints $\vx_0,\vx_1$ the conditional mean is $(1-t)\vx_0+t\vx_1$ and the variance per coordinate is $0.01t(1-t)+10^{-6}[(1-t)^2+t^2]$. We sample two uniform times, sort the interval endpoints after contracting the interval, and anneal its maximum width from 0.01 to 1 with a cosine schedule over the first 300 updates. We regress against the conditional time score, weighting squared error by its inverse conditional variance. The network takes both interval endpoints as inputs. For a left time $l$ and right time $t$, we convert its secant $u_\theta$ into a tangent by
\[
 s_\theta = u_\theta(\rvx_t,l,t)
   +(t-l)\,\mathrm{stopgrad}\big[(\partial_t+\dot{\rvx}_t^\top\nabla_{\vx})u_\theta(\rvx_t,l,t)\big].
\]
We hold $l$ and the standardized Gaussian draw fixed in this derivative. The stop-gradient operation keeps the correction fixed during parameter updates. We sum secants over 50 intervals, weighting each by its duration. A single evaluation over the full interval is also possible. Holding the checkpoints selected with 50 intervals fixed, this one-step evaluation gives mean P-logMSE of 31.44 on Selection I and 83.10 on Selection II.

\begin{table}[htbp]
\centering
\caption{\textbf{Checkpoint selection at a common update budget.} Training parameter counts include the method-specific heads. The last column counts the task--split pairs on which the final checkpoint has the lowest validation loss.}
\label{tab:checkpoints}
\footnotesize
\begin{tabular*}{\linewidth}{@{\extracolsep{\fill}}lrrrr@{}}
\toprule
Estimator & Parameters & Median step & Step range & Final checkpoint\\
\midrule
NCE & 78,145 & 150 & 100--200 & 0/10 \\
Shared TRE & 78,600 & 200 & 100--400 & 0/10 \\
\midrule
DRE-$\infty$ & 94,721 & 600 & 300--600 & 7/10 \\
D$^3$RE & 94,721 & 600 & 100--600 & 6/10 \\
ISA-DRE & 98,817 & 100 & 50--400 & 0/10 \\
OS-DRE & 171,040 & 600 & 550--600 & 6/10 \\
\midrule
\oursrow & 78,600 & 375 & 250--600 & 2/10
\\
\bottomrule
\end{tabular*}
\end{table}
\Cref{tab:checkpoints} shows that DRE-$\infty$ and OS-DRE select the final checkpoint on seven and six of ten splits, respectively. The corresponding count for \ours{} is two of ten. The ranking at longer budgets remains open.

\clearpage
\begingroup
\setlength{\intextsep}{6pt}
\setlength{\textfloatsep}{6pt}
\setlength{\floatsep}{6pt}
\subsection{Weighted conformal prediction}
\label{app:set-results}
\begin{table}[!ht]
\centering\renewcommand{\arraystretch}{0.95}
\caption{\textbf{Image prediction sets.} Coverage and full-set rates (\%) and size in labels on matched calibration draws.}
\label{tab:sets}
\footnotesize\setlength{\tabcolsep}{4.6pt}
\begin{tabularx}{\linewidth}{@{}>{\raggedright\arraybackslash}Xrrrrrrrrrr@{}}
\toprule
&\multicolumn{5}{c}{Selection I}&\multicolumn{5}{c}{Selection II}\\
\cmidrule(lr){2-6}\cmidrule(lr){7-11}
&\multicolumn{3}{c}{APS}&\multicolumn{2}{c}{NLL}&\multicolumn{3}{c}{APS}&\multicolumn{2}{c}{NLL}\\
\cmidrule(lr){2-4}\cmidrule(lr){5-6}\cmidrule(lr){7-9}\cmidrule(lr){10-11}
Estimator & Cover & Size & Full & Cover & Size & Cover & Size & Full & Cover & Size\\
\midrule
KLIEP & 88.0 & 2.73 & 1.7 & 55.4 & 1.46 & 66.9 & 2.58 & 10.2 & 20.0 & 1.39 \\
uLSIF & 82.0 & 2.33 & 0.9 & 11.4 & 0.32 & 83.5 & 2.64 & 1.8 & 3.7 & 0.24 \\
\midrule
DRE-$\infty$ & 85.4 & 2.69 & 2.8 & 58.3 & 1.65 & 86.4 & 2.95 & 3.8 & 11.9 & 0.66 \\
D$^3$RE & 85.3 & 2.45 & 0.9 & 13.9 & 0.34 & 83.3 & 2.97 & 7.8 & 19.7 & 1.21 \\
ISA-DRE & 87.3 & 2.42 & 0.0 & 0.5 & 0.01 & 87.1 & 2.50 & 0.0 & 0.0 & 0.00 \\
OS-DRE & 88.2 & 2.50 & 0.0 & 7.0 & 0.10 & 86.0 & 2.45 & 0.0 & 0.5 & 0.01
\\
\midrule
NCE & 84.1 & 3.02 & 7.4 & 79.2 & 2.73 & 78.4 & 4.35 & 29.7 & 48.3 & 3.59 \\
Shared TRE & 85.2 & 2.93 & 5.5 & 76.8 & 2.57 & 73.6 & 3.68 & 21.8 & 43.4 & 2.97
\\
\midrule
Endpoint sum & 83.8 & 3.18 & 10.1 & 82.9 & 3.00 & 82.5 & 5.56 & 45.9 & 64.8 & 5.12 \\
\oursrow & 85.9 & 3.20 & 9.6 & 84.8 & 3.01 & 86.7 & 5.94 & 49.0 & 70.1 & 5.53
\\
\bottomrule
\end{tabularx}
\end{table}
With \ours{} on Selection II, changing the score from NLL to APS increases coverage by 16.5 percentage points and size by 0.41 labels on average across paired splits (\cref{tab:sets}).

\endgroup
\subsection{Matched EEG representation controls}
\label{app:eegcontrols}
\paragraph{Time and frequency.}
In the time-domain experiment we form 28 overlapping windows of length 16 with stride six and group them into a $4\times7\times16$ tensor. MP-TT uses ranks $(2,3)$. We average the reconstructions wherever windows overlap to recover the 178 original positions. Without compression this operation is the identity. Each table reports the mean and sample standard deviation on the same five splits. We rank unrounded means within each input type.

\begin{table}[!ht]
\centering
\begin{minipage}[t]{.465\linewidth}
\centering
\caption{\textbf{UCI time samples.} The last row applies MP-TT to the delay embedding of each segment.}
\label{tab:timedomain}
\footnotesize\setlength{\tabcolsep}{2pt}
\begin{tabularx}{\linewidth}{@{}Xrr@{}}
\toprule
Method & AUROC $\uparrow$ & Log loss $\downarrow$\\
\midrule
KLIEP & $0.354\pm0.070$ & $0.716\pm0.012$ \\
uLSIF & $0.482\pm0.039$ & $10.290\pm0.699$ \\
\midrule
NCE & $0.881\pm0.049$ & $0.480\pm0.113$ \\
Shared TRE & $\underline{0.920}\pm0.017$ & $\underline{0.386}\pm0.056$ \\
\midrule
DRE-$\infty$ & $0.720\pm0.071$ & $0.597\pm0.045$ \\
D$^3$RE & $0.672\pm0.113$ & $0.635\pm0.084$ \\
ISA-DRE & $0.501\pm0.063$ & $0.706\pm0.029$ \\
OS-DRE & $0.659\pm0.023$ & $0.646\pm0.021$ \\
\midrule
w/o TT (time) & $\mathbf{0.923}\pm0.016$ & $\mathbf{0.363}\pm0.047$ \\
\midrule
\rowcolor{oursbg}\ours{} (ours) & $0.861\pm0.037$ & $0.463\pm0.060$
\\
\bottomrule
\end{tabularx}
\end{minipage}\hfill
\begin{minipage}[t]{.515\linewidth}
\centering
\caption{\textbf{UCI spectral controls.} Each input uses the same 20 windows and 14 frequency bins per segment.}
\label{tab:spectralcontrol}
\footnotesize\setlength{\tabcolsep}{2pt}
\begin{tabularx}{\linewidth}{@{}Xrr@{}}
\toprule
Method & AUROC $\uparrow$ & Log loss $\downarrow$\\
\midrule
NCE & $0.9854\pm0.0106$ & $0.1917\pm0.1126$ \\
Shared TRE & $0.9867\pm0.0114$ & $0.1488\pm0.0764$ \\
w/o TT & $0.9856\pm0.0130$ & $0.1558\pm0.0902$ \\
\midrule
Uncorrected TT & $0.9874\pm0.0088$ & $0.1464\pm0.0692$ \\
Matrix, rank 2 & $0.9927\pm0.0082$ & $0.1118\pm0.0822$ \\
Matrix, rank 3 & $0.9919\pm0.0082$ & $0.1217\pm0.0799$ \\
\midrule
MP-TT + NCE & $0.9900\pm0.0080$ & $0.1688\pm0.1020$ \\
MP-TT + Shared TRE & $0.9912\pm0.0068$ & $0.1248\pm0.0667$ \\
\midrule
Mean + NCE & $0.9933\pm0.0053$ & $0.1280\pm0.0851$ \\
Mean + Shared TRE & $\underline{0.9944}\pm0.0049$ & $\underline{0.0971}\pm0.0571$ \\
Mean + five paths & $\mathbf{0.9948}\pm0.0043$ & $\mathbf{0.0950}\pm0.0533$ \\
\midrule
\oursrow & $0.9918\pm0.0076$ & $0.1185\pm0.0755$
\\
\bottomrule
\end{tabularx}
\end{minipage}
\end{table}

On waveforms, the temporal embedding raises log loss on every split (\cref{tab:timedomain}). On spectra, correcting the means reduces error from 0.1464 to 0.1185. The matrix controls unfold each segment into a $20\times14$ array, apply truncated SVD and restore each frequency mean. Rank two uses 82 scalars and gives 0.1118, while rank three uses 116 and gives 0.1217. Mean repeats the 14 temporal averages at each window. With MP-TT fixed, the five-path estimator improves on one path in mean loss (0.1185 versus 0.1248) and on two of five individual splits (\cref{tab:spectralcontrol}).

\clearpage
\subsection{Paired estimates under controlled EEG selection}
\label{app:selectiongroups}
We form four disjoint groups of four Sleep-EDF participants and eight disjoint pairs of Helsinki infants. We fit each group separately and test on other time blocks from the same people. For each of three training and validation draws, we change the initialization and minibatch seed and keep the test blocks fixed. We average the three results within each group, then give every group equal weight. The two Sleep-EDF tasks share 2,648 test epochs. Helsinki contributes 986 test windows.

\begin{table}[ht]
\centering
\caption{\textbf{Participant groups in \cref{fig:selectioneeg}.} Each row gives the finite population and test counts, then P-logMSE ($\downarrow$) and, for Helsinki, seizure time error in percentage points ($\downarrow$), averaged over three draws. We compare \ours{} (ours) with the strongest baseline by mean P-logMSE for each task in \cref{tab:selectioneeg}. Both use 5\% prediction smoothing. Bold marks the lower error or a tie.}
\label{tab:selectiongroups}
\footnotesize
\setlength{\tabcolsep}{4pt}
\begin{tabularx}{\linewidth}{@{}clrr*{4}{>{\centering\arraybackslash}X}@{}}
\toprule
& & & & \multicolumn{2}{c}{Transient $\sigma$} & \multicolumn{2}{c}{Mean spectrum}\\
\cmidrule(lr){5-6}\cmidrule(lr){7-8}
Group & Sleep-EDF IDs & $N$ & Test & NCE & \ours{} & OS-DRE & \ours{}\\
\midrule
1 & 2, 3, 42, 43 & 2,914 & 566 & $8.2992$ & $\mathbf{8.1627}$ & $\mathbf{2.9252}$ & $3.1041$ \\
2 & 4, 10, 44, 50 & 3,893 & 790 & $\mathbf{7.3075}$ & $7.4762$ & $\mathbf{1.9007}$ & $2.0328$ \\
3 & 11, 12, 51, 53 & 3,202 & 674 & $8.2566$ & $\mathbf{7.2551}$ & $2.3941$ & $\mathbf{2.1619}$ \\
4 & 14, 15, 54, 55 & 3,196 & 618 & $8.6473$ & $\mathbf{8.4259}$ & $2.9542$ & $\mathbf{2.8829}$ \\
\midrule
& & & & \multicolumn{2}{c}{P-logMSE} & \multicolumn{2}{c}{Seizure time MAE (pp)}\\
\cmidrule(lr){5-6}\cmidrule(lr){7-8}
Group & Helsinki IDs & $N$ & Test & Shared TRE & \ours{} & Shared TRE & \ours{}\\
\midrule
1 & 1, 2 & 559 & 113 & $\mathbf{5.7405}$ & $5.8827$ & $\mathbf{13.3506}$ & $13.5950$ \\
2 & 3, 4 & 436 & 95 & $6.4534$ & $\mathbf{5.0983}$ & $\mathbf{1.0666}$ & $1.6726$ \\
3 & 5, 6 & 486 & 99 & $\mathbf{7.5518}$ & $8.2366$ & $\mathbf{3.1463}$ & $4.5972$ \\
4 & 7, 8 & 473 & 77 & $\mathbf{5.3677}$ & $5.8076$ & $\mathbf{0.0000}$ & $\mathbf{0.0000}$ \\
5 & 9, 10 & 511 & 93 & $3.6747$ & $\mathbf{2.9042}$ & $\mathbf{0.0000}$ & $\mathbf{0.0000}$ \\
6 & 11, 12 & 668 & 143 & $\mathbf{9.0478}$ & $9.6717$ & $8.9707$ & $\mathbf{8.4777}$ \\
7 & 13, 14 & 1,072 & 212 & $6.3222$ & $\mathbf{6.2987}$ & $\mathbf{8.3917}$ & $8.4301$ \\
8 & 15, 16 & 737 & 154 & $\mathbf{7.7415}$ & $7.8785$ & $15.0725$ & $\mathbf{15.0096}$
\\
\bottomrule
\end{tabularx}
\end{table}

\paragraph{Variation by group.}
The mean difference between \ours{} and Shared TRE on Helsinki is $-0.0152$. Taking the first four pairs alone gives $-0.0221$ and the next four give $-0.0083$. Across individual draws, each method has the lower error 12 times. Omitting the second pair reverses the sign of the overall difference. The mean ordering thus depends on which participants enter the comparison, even with the same sampling law and training budget.

\paragraph{Scope of prediction smoothing.}
At the true ratio $r=p/q$, the smoothing transformation gives the ratio of $(1-\eta)P+\eta Q$ to $(1-\eta)Q+\eta P$. We smooth predictions only after fitting on the original samples. This can bias estimates of $r$, our reference. The predicted weight cannot exceed 19, close to the design ceiling of 20. We selected the reporting protocol after exploratory comparisons on these records. Accuracy outside this bounded range remains untested.

\begin{table}[!ht]
\centering
\caption{\textbf{Controlled EEG selection by task.} P-logMSE is the mean $\pm$ sample SD over four Sleep-EDF groups or eight Helsinki groups. Time is mean inference latency in $\mu$s per window. MAE is mean absolute error in percentage points of nightly relative $\sigma$ power or seizure time per infant. Bold and underline mark the lowest and second-lowest means per column.}
\label{tab:selectioncost}
\footnotesize
\setlength{\tabcolsep}{3.7pt}
\setlength{\aboverulesep}{1.5pt}\setlength{\belowrulesep}{1.5pt}
\begin{tabularx}{\linewidth}{@{}>{\raggedright\arraybackslash}Xrrr@{\hspace{9pt}}rrr@{\hspace{9pt}}rrr@{}}
\toprule
& \multicolumn{3}{c}{Sleep-EDF, transient $\sigma$} & \multicolumn{3}{c}{Sleep-EDF, mean spectrum} & \multicolumn{3}{c}{Helsinki}\\
\cmidrule(lr){2-4}\cmidrule(lr){5-7}\cmidrule(lr){8-10}
Estimator & P-logMSE $\downarrow$ & Time $\downarrow$ & MAE $\downarrow$ & P-logMSE $\downarrow$ & Time $\downarrow$ & MAE $\downarrow$ & P-logMSE $\downarrow$ & Time $\downarrow$ & MAE $\downarrow$\\
\midrule
Logistic & $10.3681\pm0.53$ & $\mathbf{3.1}$ & $1.0368$ & $2.8489\pm0.82$ & $\mathbf{3.1}$ & $\mathbf{0.7048}$ & $6.7234\pm2.51$ & $\mathbf{3.3}$ & $8.1283$ \\
Gaussian & $13.5079\pm2.30$ & $14.6$ & $1.0579$ & $6.8718\pm1.84$ & $14.7$ & $1.4858$ & $10.4330\pm4.43$ & $174.7$ & $8.8818$ \\
\midrule
KLIEP & $8.3757\pm1.73$ & $20.2$ & $1.0375$ & $5.6434\pm1.60$ & $20.6$ & $1.8513$ & $8.6817\pm3.27$ & $19.6$ & $6.3809$ \\
uLSIF & $14.0874\pm2.64$ & $\underline{13.9}$ & $1.0687$ & $10.0003\pm3.74$ & $\underline{14.0}$ & $2.3992$ & $8.7137\pm3.56$ & $\underline{12.9}$ & $7.1233$ \\
\midrule
NCE & $\underline{8.1276}\pm0.57$ & $25.4$ & $1.0319$ & $2.8022\pm0.61$ & $25.3$ & $1.0861$ & $6.8200\pm1.57$ & $25.6$ & $7.2772$ \\
Shared TRE & $8.1389\pm0.48$ & $20.1$ & $\mathbf{1.0124}$ & $2.6185\pm0.38$ & $20.0$ & $\underline{0.9967}$ & $\underline{6.4875}\pm1.65$ & $20.1$ & $\mathbf{6.2498}$ \\
\midrule
DRE-$\infty$ & $8.4727\pm0.60$ & $2429.9$ & $1.0358$ & $3.0212\pm0.28$ & $2431.2$ & $1.0798$ & $6.6550\pm1.51$ & $2438.3$ & $8.6685$ \\
D$^3$RE & $8.4945\pm0.76$ & $2408.8$ & $1.0615$ & $2.9442\pm0.28$ & $2414.2$ & $1.1668$ & $6.5690\pm1.65$ & $2439.9$ & $7.5532$ \\
ISA-DRE & $8.2319\pm0.47$ & $3228.6$ & $\underline{1.0141}$ & $8.6304\pm0.23$ & $3236.2$ & $2.5719$ & $8.2038\pm1.58$ & $3250.7$ & $\underline{6.3767}$ \\
OS-DRE & $8.1366\pm0.65$ & $28.0$ & $1.0448$ & $\mathbf{2.5435}\pm0.50$ & $28.5$ & $1.0967$ & $6.8187\pm1.77$ & $28.8$ & $7.5889$ \\
\midrule
\oursrow & $\mathbf{7.8300}\pm0.55$ & $56.2$ & $1.0360$ & $\underline{2.5454}\pm0.53$ & $57.2$ & $1.0660$ & $\mathbf{6.4723}\pm2.10$ & $73.8$ & $6.4728$
\\
\bottomrule
\end{tabularx}
\end{table}

\end{document}